%% file: main.tex
\documentclass[letterpaper,10pt,conference,dvips]{ieeeconf}  % Comment this line out if you need a4paper

\IEEEoverridecommandlockouts                              % This command is only needed if 
\usepackage{graphics,graphicx} % for pdf, bitmapped graphics files
\usepackage{epsfig} % for postscript graphics files
\usepackage{amsmath} % assumes amsmath package installed
\usepackage{amssymb}  % assumes amsmath package installed
\usepackage{enumerate}
\usepackage{flushend}
\usepackage{cite}
\usepackage{color}
\usepackage{float}
\def\bAs{\mbox{\scriptsize{\boldmath$A$}}}

\def\bth{\mbox{\boldmath$\theta$}}
\def\ddth{\mbox{$\ddot{\theta}$}}

\def\dth{\mbox{$\dot{\theta}$}}

\def\bg{\mbox{\boldmath$g$}}

\def\bM{\mbox{\boldmath$M$}}

\def\bA{\mbox{\boldmath$A$}}

\def\bB{\mbox{\boldmath$B$}}
\def\bx{\mbox{\boldmath$x$}}

\def\bu{\mbox{\boldmath$u$}}

\def\bS{\mbox{\boldmath$S$}}

\title{\LARGE \bf
Generation of Steady Wheel Gait for Planar X-shaped Walker\\
with Reaction Wheel
}

\author{Fumihiko Asano$^{1}$, Taiki Sedoguchi$^{1}$ and Cong Yan$^{2}$% <-this % stops a space
\thanks{This research was partially supported by Grant-in-Aid for Scientific Research (C) No. 23K03727, provided by the Japan Society for the Promotion of Science (JSPS).}% <-this % stops a space
\thanks{$^{1}$F. Asano and T. Sedoguchi are with the Graduate School of Advanced Science and Technology, Japan Advanced Institute of Science and Technology, 1-1 Asahidai, Nomi, Ishikawa 923-1292, Japan
        {\tt\small \{fasano,sedoguchi\}@jaist.ac.jp}}%
\thanks{$^{2}$C. Yan is with the Department of Mechanical Engineering, Ritsumeikan University, 1-1-1 Nojihigashi, Kusatsu, Shiga 525-8577, Japan {\tt\small gansou@fc.ritsumei.ac.jp}}%
}

\begin{document}

\maketitle
\thispagestyle{empty}
\pagestyle{empty}

%%%%%%%%%%%%%%%%%%%%%%%%%%%%%%%%%%%%%%%%%%%%%%%%%%%%%%%%%%%%%%%%%%%%%%%%%%%%%%%%
\begin{abstract}
\input{abst}
\end{abstract}
%%%%%%%%%%%%%%%%%%%%%%%%%%%%%%%%%%%%%%%%%%%%%%%%%%%%%%%%%%%%%%%%%%%%%%%%%%%%%%%%
\setlength{\arraycolsep}{1.8pt}
%\setlength{\abovedisplayskip}{5.0pt}
%\setlength{\belowdisplayskip}{5.0pt}
%%%%%%%%%%%%%%%%%%%%%%%%%%%%%%%%%%%%%%%%%%%%%%%%%%%%%%%%%%%%%%%%%%%%%%%%%%%%%%%%
\input{sec1_revised}
\input{sec2}

\input{sec3}
\input{sec4_revised}

\end{document}

%% file: abst.tex
%This paper addresses the problem of realizing a novel robotic bipedal locomotion called wheel gait, which is achieved by rotating the stance and swing legs in the same direction. 
%Second, the condition for stabilizing zero dynamics is formulated as the time integral value of control input to the reaction wheel for one step becomes zero, and the control system for achieving this is designed based on the method of continuous-time output deadbeat control. 
This paper addresses the problem of generating a steady wheel gait, which is achieved by rotating the stance and swing legs in the same direction. First, a model of a planar 3-DOF X-shaped walker with a reaction wheel is introduced, and the mathematical equations are described. Second, the condition for achieving periodic angular velocity of the reaction wheel is formulated by setting the time integral of the net control torque over one step to zero, and the control system for achieving this is designed based on the method of continuous-time output deadbeat control. Third, a typical steady wheel gait of the linearized model is numerically generated, and its extension to the nonlinear model is discussed. Although the nonlinear model has only one nonlinear term in the gravity term, numerical simulations show that there is a big gap between this and the linearized model. Through analysis of the typical nonlinear wheel gaits, the difficulty of achieving the same walking speed as the linearized model is discussed.

%% file: sec1_revised.tex
\section{INTRODUCTION}

In a simple compass-like bipedal robot with two leg frames connected at an actuated hip joint, the hip-joint actuator applies equal and opposite torques to the stance and swing legs, enabling a walking motion similar to human walking (normal gait). In a typical normal gait, the stance leg rotates forward around the ground-contact point, whereas the swing leg rotates in the opposite direction and overtakes the stance leg. The opposite directions of rotation of the two leg frames are thus a characteristic feature of this gait. When walking with two leg frames of the same length, however, ensuring sufficient swing-foot clearance is a major issue. In order to solve this problem, the authors have been investigating a form of bipedal locomotion called wheel gait, in which the two leg frames rotate in the same direction. This problem was previously addressed by Kieffer and Bale \cite{Kieffer}. They introduced a planar 3-DOF X-shaped walker with a reaction wheel sandwiched between two leg frames, and discussed methods for generating wheel and inchworm gaits. Subsequently, Spong et al. investigated methods for generating normal gaits using the same model \cite{Spong,Spong2}. Several other studies have investigated legged robots with an additional body, such as a torso or reaction wheel, between the two leg frames \cite{Rouchon,Kinugasa,Alba,Brito}. In models where the center of mass (COM) of each leg frame is below the hip joint, gravity can induce natural swinging motion of the legs, which can facilitate efficient gait generation on gently inclined or level ground with small actuation. A major feature of the X-shaped walker model, however, is that the COM of each leg frame is located at the hip joint, so gravity does not induce natural swinging motion of the swing leg about the hip joint. As investigated mathematically and experimentally by Asano \cite{ICRA2010}, this presents a difficulty in generating a stable passive-dynamic gait on a gentle downhill.

An attractive feature of the wheel gait is that it avoids the swing-foot clearance problem associated with foot scuffing at midstance in normal gaits. Generating a steady wheel gait with a body structure consisting only of leg frames is challenging. Introducing a reaction wheel also raises the problem of ensuring the periodicity of its motion.

The purpose of our study is to formulate the mathematical equations of a 3-DOF X-shaped walker and the periodicity conditions for its reaction-wheel dynamics, and to identify problems in the design of its control system. First, we introduce the X-shaped walker model that consists of two identical leg frames and a reaction wheel sandwiched between them, and develop the mathematical equations of motion and collision. Second, we discuss the conditions for achieving periodic motion of the reaction wheel, which constitutes the zero dynamics, and design a control system for generating a steady wheel gait based on the method of continuous-time output deadbeat control (CODC) \cite{JRM,SI2012}. Third, we numerically generate a typical wheel gait of the linearized model, and discuss the problems in extension to the nonlinear model. Through numerical investigations, we show that the wheel gaits of the linearized and nonlinear models can differ substantially, and that the steady step period of the nonlinear model is more than twice that of the linearized model in the numerical examples considered.

%% file: sec2.tex
\section{MODELING}

\begin{figure}[!t]
\vspace*{1.5mm}
\centering
\hspace*{0.5mm}
\includegraphics[width=0.96\linewidth]{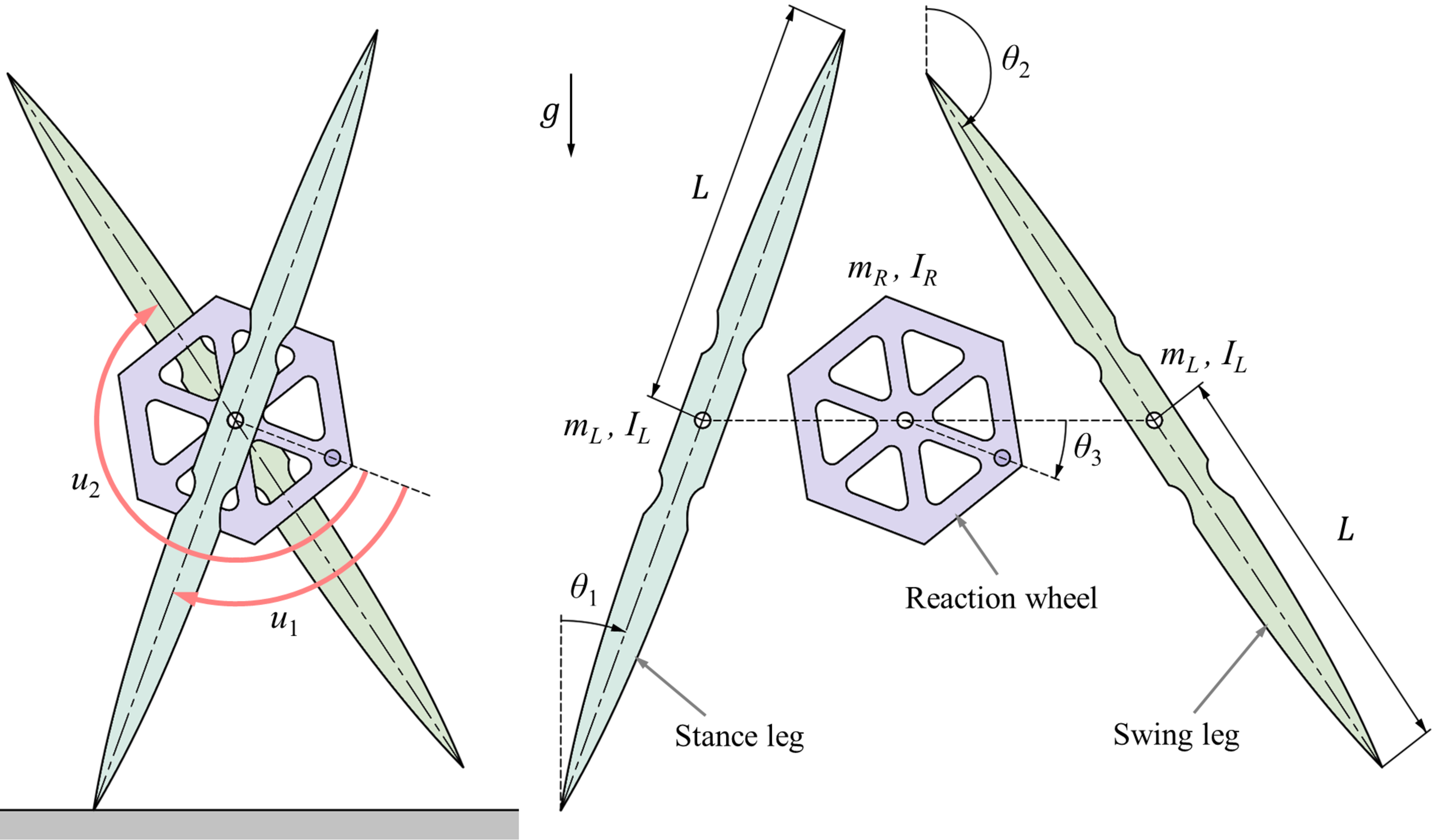}
\vspace*{-1mm}
\caption{Model of planar X-shaped walker with reaction wheel}
\label{fig2.01}
\vspace*{-3.0mm}
\end{figure}

Fig. \ref{fig2.01} shows the overview and coordinate system of the robot. This is a 3-DOF model consisting of two identical leg frames and a reaction wheel sandwiched between them. We assume that the stance foot is in contact with the ground at one point without sliding. Here, $\theta_1$ and $\theta_2$ are the absolute angles of the stance and swing legs relative to the vertical up direction, and $\theta_3$ is that of the reaction wheel with respect to the horizontal forward direction. The mass and inertia moment around the COM of the leg frame are $m_L$ and $I_L$, and those of the reaction wheel are $m_R$ and $I_R$. These are connected to each other via coaxial active joints, and each COM is located on the axis. $L$ is half the length of the leg frame. The walker can apply a control torque $u_1$ with a positive clockwise direction from the reaction wheel to the stance leg, and a control torque $u_2$ from the reaction wheel to the swing leg.
Let $\bth = 
\left[
\begin{array}{ccc}
\theta_1 & \theta_2 & \theta_3
\end{array}
\right]^{\rm T}
$ be the generalized coordinate vector. The robot equation of motion then becomes
$\bM \ddot{\bth} + \bg = \bS \bu$
where
\begin{eqnarray*}
\bM &=& \left[
\begin{array}{ccc}
m L^2 + I_L & 0 & 0 \\
0 & I_L & 0 \\
0 & 0 & I_R
\end{array} \right], \ \ 
\bg = 
\left[
\begin{array}{c}
-mgL \sin \theta_1 \\
0 \\
0
\end{array}
\right], \\ 
\bS &=& 
\left[
\begin{array}{cc}
1 & 0 \\
0 & 1 \\
-1 & -1
\end{array}
\right], \ \ 
\bu = 
\left[
\begin{array}{c}
u_1 \\
u_2
\end{array}
\right],
\end{eqnarray*}
and $m := 2 m_L + m_R$ is the robot's total mass.

\begin{figure*}[!t]
\vspace*{1.0mm}
\centering
\includegraphics[width=0.96\linewidth]{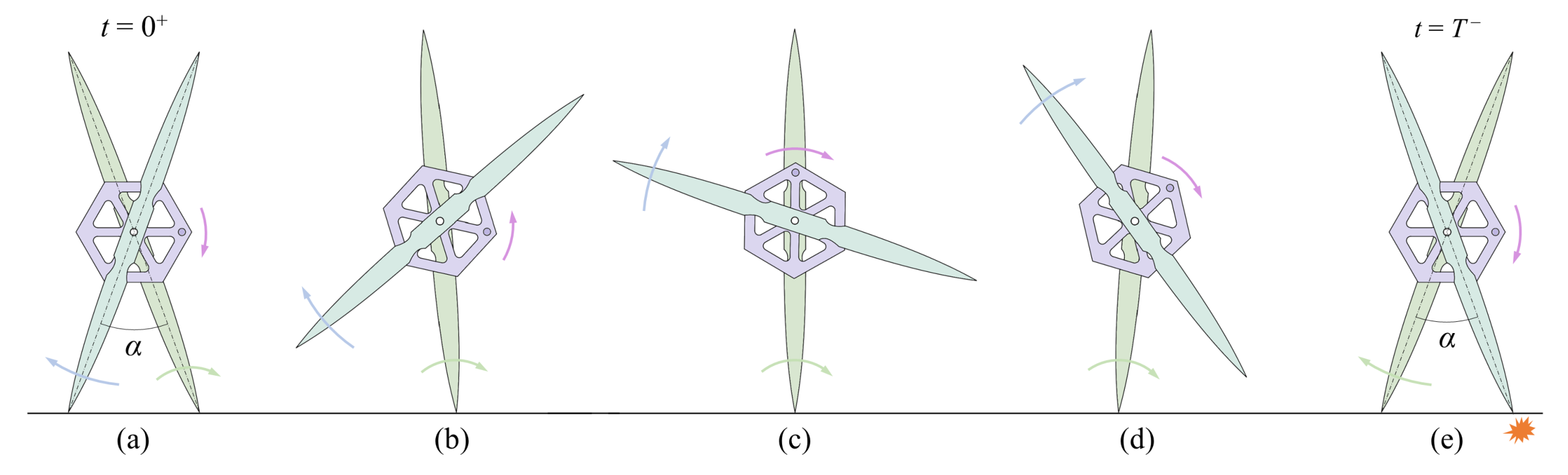}\\
\vspace*{-4mm}
\caption{Motion sequence in wheel gait}
\label{fig2.02}
\vspace*{-4.0mm}
\end{figure*}

As described later, the motions of the stance and swing legs are strictly and preferentially controlled to follow their desired time trajectories so that the stance-leg exchange collision can be always performed in the same state and posture according to the method of CODC. In the following, the superscripts ``$-$'' and ``$+$'' shall denote immediately before and immediately after impact, and $T$ shall denote the step period defined as the time interval from an instant of stance-leg exchange to the next, which is identical to the target settling time. As illustrated in Fig. \ref{fig2.02}(a), the walker shall always start motion from the following target state immediately after impact.
\begin{equation}
\left[
\begin{array}{c}
\theta_1 \\
\theta_2 \\
\theta_3
\end{array}
\right]^+ = 
\left[
\begin{array}{c}
\theta_1 \left( 0^+ \right) \\
\theta_2 \left( 0^+ \right) \\
\theta_3 \left( 0^+ \right)
\end{array}
\right] = 
\left[
\begin{array}{c}
-\frac{\alpha}{2} \\
\frac{\alpha}{2} \\
\theta_3^{\ast}
\end{array}
\right]
\label{eq2.02}
\end{equation}
Here, $\alpha$ is the magnitude of the relative hip-joint angle at impact. By appropriately controlling the motion during the single-limb support phase, the terminal state shown in Fig. \ref{fig2.02}(e) is always settled to the following state immediately before the next impact.
\begin{equation}
\left[
\begin{array}{c}
\theta_1 \\
\theta_2 \\
\theta_3
\end{array}
\right]^- = 
\left[
\begin{array}{c}
\theta_1 \left( T^- \right) \\
\theta_2 \left( T^- \right) \\
\theta_3 \left( T^- \right)
\end{array}
\right] = 
\left[
\begin{array}{c}
\frac{\alpha}{2} \\
\pi - \frac{\alpha}{2} \\
\theta_3^{\ast}
\end{array}
\right]
\label{eq2.03}
\end{equation}
After stance-leg exchange, this is reset to Eq. (\ref{eq2.02}) again. The angular positions of the leg frames, $\theta_1$ and $\theta_2$, can be controlled to follow their desired trajectories, whereas achieving periodic motion of the reaction wheel requires careful control design. For simplicity, in this paper we set the target initial and terminal angular positions, $\theta_3^*=\theta_3(0^+)=\theta_3(T^-)$, to zero. The remaining problem is to determine the target initial angular velocity consistent with these boundary conditions, as described later.
%The angular positions of the leg frames, $\theta_1$ and $\theta_2$, can be controlled without difficulty, but stabilizing zero dynamics of the reaction wheel is not easy. For simplicity, in this paper we set the target initial and terminal angular positions, $\theta_3^{\ast} = \theta_3 \left( 0^+ \right) = \theta_3 \left( T^- \right)$, to zero. The problem in stabilizing zero dynamics is how to determine the target initial angular velocity as described later.

We assume that the rear foot takes off immediately after the fore foot makes a completely inelastic collision with the ground. The X-shaped walker has a special property that the angular velocity of the rear leg does not change at collision, that is, $\dth_1^- = \dth_2^+$ holds \cite{Kieffer}\cite{Spong}\cite{ARM2023}. The angular velocity of the reaction wheel is also not affected by collision, and $\dth_3^- = \dth_3^+$ holds. Only the angular velocity of the fore leg decreases by collision, and the relationship is specified as $\dth_1^+ = \xi \dth_2^-$. The transition equation of the angular velocities then becomes
\begin{equation}
\left[
\begin{array}{c}
\dth_1 \\
\dth_2 \\
\dth_3
\end{array}
\right]^+ = 
\left[
\begin{array}{ccc}
0 & \xi & 0 \\
1 & 0 & 0 \\
0 & 0 & 1
\end{array}
\right]
\left[
\begin{array}{c}
\dth_1 \\
\dth_2 \\
\dth_3
\end{array}
\right]^-,
\label{eq2.04}
\end{equation}
where
\begin{equation}
\xi = \frac{m L^2 \cos \alpha + I_L}{m L^2 + I_L},
\label{eq2.05}
\end{equation}
and this is a positive constant less than $1$. As described in the next section, in this paper, we design the motion control system so that the angular velocities of the stance and swing legs reach the same terminal value $\dth_1^{\ast}$ immediately before the next impact, that is, $\dth_1 \left( T^- \right) = \dth_2 \left( T^- \right) = \dth_1^{\ast}$ is achieved. The angular velocity of the reaction wheel is also controlled to achieve $\dth_3 \left( 0^+ \right) = \dth_3 \left( T^- \right) = \dth_3^{\ast}$ by appropriately setting the control parameters. The target steady initial state then becomes
\begin{equation}
\left[
\begin{array}{c}
\dth_1 \\
\dth_2 \\
\dth_3
\end{array}
\right]^+ = 
\left[
\begin{array}{c}
\dth_1 \left( 0^+ \right) \\
\dth_2 \left( 0^+ \right) \\
\dth_3 \left( 0^+ \right)
\end{array}
\right] = 
\left[
\begin{array}{ccc}
0 & \xi & 0 \\
1 & 0 & 0 \\
0 & 0 & 1
\end{array}
\right]
\left[
\begin{array}{c}
\dth_1^{\ast} \\
\dth_1^{\ast} \\
\dth_3^{\ast}
\end{array}
\right] = 
\left[
\begin{array}{c}
\xi \dth_1^{\ast} \\
\dth_1^{\ast} \\
\dth_3^{\ast}
\end{array}
\right].
\label{eq2.06}
\end{equation}

%% file: sec3.tex
\section{CONTROL SYSTEM DESIGN}

\subsection{Input-output Linearization for Generating Leg Motions}

In the robot equation of motion described above, the equations of the stance-leg, the swing leg, and the reaction wheel are respectively specified as
\begin{eqnarray}
\left(
m L^2 + I_L
\right) \ddth_1 - m g L \sin \theta_1 &=& u_1, 
\label{eq3.01a}
\\
I_L \ddth_2 &=& u_2, 
\label{eq3.01b}
\\
I_R \ddth_3 &=& - u_1 - u_2.
\label{eq3.01c}
\end{eqnarray}
Since the motions of $\theta_1$ and $\theta_2$ are decoupled, we can consider input-output linearization for them independently. The control input $u_1$ for achieving $\ddth_1 = v_1$ can be determined as
\begin{equation}
u_1 = 
\left(
m L^2 + I_L
\right) v_1 - m g L \sin \theta_1,
\label{eq3.02}
\end{equation}
whereas the control input $u_2$ for achieving $\ddth_2 = v_2$ can be determined as
\begin{equation}
u_2 = 
I_L v_2.
\label{eq3.03}
\end{equation}
The state-space realization for $\ddth_j = v_j \ \left( j \in \{ 1, 2 \} \right)$ becomes
\begin{equation}
\frac{\rm d}{{\rm d}t} 
\left[
\begin{array}{c}
\theta_j \\
\dth_j
\end{array}
\right] = 
\left[
\begin{array}{cc}
0 & 1 \\
0 & 0
\end{array}
\right]
\left[
\begin{array}{c}
\theta_j \\
\dth_j
\end{array}
\right] + 
\left[
\begin{array}{c}
0 \\
1
\end{array}
\right] v_j.
\label{eq3.04}
\end{equation}
Hereinafter, we denote Eq. (\ref{eq3.04}) as $\dot{\bx}_j = \bA \bx_j + \bB v_j$. The analytical solution of $\bx_j$ at $t$ can be solved as
\begin{equation}
\bx_j (t) = {\rm e}^{\bAs t} \bx_j \left( 0^+ \right)
+ \int_{0^+}^{t} {\rm e}^{\bAs (t - \tau)} \bB v_j (\tau) {\rm d}\tau.
\label{eq3.05}
\end{equation}

%\subsection{Stability Condition of Zero Dynamics}
\subsection{Periodicity Condition of Zero Dynamics}

As previously described, the angular positions of the leg frames, $\theta_1$ and $\theta_2$, are preferentially controlled to generate a steady wheel gait. Instead, the reaction wheel behaves as zero dynamics, and the periodicity of its angular velocity is ensured by setting the time integral of the net control torque over one step to zero as described in the following. The time integral of Eq. (\ref{eq3.01c}) becomes
\begin{eqnarray}
\int_{0^+}^{T^-}
I_R \ddth_3 \ {\rm d}\tau &=& 
I_R \left(
\dth_3 
\left( T^- \right)
- \dth_3 \left( 0^+ \right)
\right) \nonumber \\
&=& 
-\int_{0^+}^{T^-}
\left(
u_1 (\tau) + u_2 (\tau) 
\right)
{\rm d}\tau,
\label{eq3.06}
\end{eqnarray}
and the condition for achieving periodic angular velocity of the reaction wheel is found to be $
\dth_3 \left( T^- \right) = \dth_3 \left( 0^+ \right)$. This is equivalent to the condition $J_1 + J_2 = 0$ where
\begin{equation}
J_1 := \int_{0^+}^{T^-}
u_1 (\tau)
{\rm d}\tau, \ \ 
J_2 := \int_{0^+}^{T^-}
u_2 (\tau) 
{\rm d}\tau.
\label{eq3.07}
\end{equation}

The angular position immediately before the next impact can be solved as
\begin{eqnarray}
\theta_3 
\left( T^- \right)
&=& \theta_3 \left( 0^+ \right) + \dth_3 \left( 0^+ \right) T \nonumber \\
& & +
\int_{0^+}^{T^-}
\frac{
\left(
u_1 (\tau) + u_2 (\tau) 
\right) 
\left( \tau - T \right)}{I_R}
{\rm d}\tau.
\label{eq3.08}
\end{eqnarray}
Then, under the conditions of $J_1 + J_2 = 0$ and $\theta_3 \left( T^- \right) = \theta_3 \left( 0^+ \right)$, the target angular velocity immediately after impact can be solved as
\begin{equation}
\dth_3 \left( 0^+ \right) = -
\int_{0^+}^{T^-}
\frac{
\left(
u_1 (\tau) + u_2 (\tau) 
\right) 
\tau}{I_R T}
{\rm d}\tau.
\label{eq3.09}
\end{equation}
An approximate analytical solution for $\dth_3^{\ast} := \dth_3 \left( T^- \right) = \dth_3 \left( 0^+ \right)$ can be obtained using a linearized model. The solution to the nonlinear model, however, can only be obtained by conducting numerical integration for one step.

\subsection{Design of CODC for Swing-leg Motion}

The angular position and angular velocity of the swing leg immediately after impact are always $\theta_2 \left( 0^+ \right) = \frac{\alpha}{2}$ and $\dth_2 \left( 0^+ \right) = \dth_{1}^{\ast}$, and those immediately before the next impact to be achieved are $\theta_2 \left( T^- \right) = \pi - \frac{\alpha}{2}$ and $\dth_2 \left( T^- \right) = \dth_{1}^{\ast}$. As the easiest way to smoothly interpolate these states, we consider a CODC system in the following.

The time integral of the swing-leg motion for one step becomes
\begin{equation}
\int_{0^+}^{T^-}
\!\!\!
I_L \ddth_2 \ {\rm d}\tau = 
I_L \left(
\dth_2 
\left( T^- \right)
- \dth_2 \left( 0^+ \right)
\right) = 
\int_{0^+}^{T^-}
\!\!\!
u_2 (\tau) {\rm d}\tau.
\label{eq3.10}
\end{equation}
The condition necessary for $\dth_2 \left( T^- \right) = \dth_2 \left( 0^+ \right)$ is therefore equivalent to $J_2 = 0$. 
In the target swing-leg motion to be realized, however, $\dth_2 \left( T^- \right) = \dth_2 \left( 0^+ \right) = \dth_{1}^{\ast}$ holds. Therefore, $J_2 = 0$ also holds automatically, and the target terminal conditions to be met are finally found to be two; the condition for the angular position and that for the angular velocity mentioned above. It is then sufficient to consider $v_2$ as a linear time function with two undetermined coefficients, that is, $v_2 (t) = \beta_1 t + \beta_0 =: \ddth_{2{\rm d}}(t)$. By substituting this into Eq. (\ref{eq3.01b}) and solving the terminal state, the target condition can be obtained as
\begin{eqnarray}
\hspace*{-5mm}
\bx_2 \left( T^- \right) &=& {\rm e}^{\bAs T} \bx_2 \left( 0^+ \right)
+ \int_{0^+}^{T^-} {\rm e}^{\bAs (T - \tau)} \bB v_2 (\tau) {\rm d}\tau \nonumber \\
\hspace*{-5mm}
&=& 
\left[
\begin{array}{c}
\frac{\alpha}{2} + \frac{\beta_1 T^3}{6} + \frac{\beta_0 T^2}{2} + \dth_{1}^{\ast} T
\\
\frac{\beta_1 T^2}{2} + \beta_0 T + \dth_{1}^{\ast}
\end{array}
\right] = 
\left[
\begin{array}{c}
\pi - \frac{\alpha}{2}
\\
\dth_{1}^{\ast}
\end{array}
\right] \! .
\label{eq3.11}
\end{eqnarray}
By solving Eq. (\ref{eq3.11}) for $\beta_1$ and $\beta_0$, we obtain
\begin{eqnarray}
\beta_1 &=& \frac{12}{T^3}
\left( \dth_{1}^{\ast} T + \alpha - \pi \right), \\ 
\beta_0 &=& - \frac{6}{T^2}
\left( \dth_{1}^{\ast} T + \alpha - \pi \right).
\label{eq3.12}
\end{eqnarray}

\subsection{Design of CODC for Stance-leg Motion}

The angular position and angular velocity of the stance leg immediately after impact are always $\theta_1 \left( 0^+ \right) = -\frac{\alpha}{2}$ and $\dth_1 \left( 0^+ \right) = \xi \dth_{1}^{\ast}$, and those immediately before the next impact to be achieved are $\theta_1 \left( T^- \right) = \frac{\alpha}{2}$ and $\dth_1 \left( T^- \right) = \dth_{1}^{\ast}$. To smoothly interpolate these states, we consider a CODC system again.

As described in the previous subsection, the condition $J_2 = 0$ has already been achieved, and the target conditions to be met are now found to be three; the condition for the terminal angular position, that for the terminal angular velocity, and $J_1 = 0$. It is then sufficient to consider $v_1$ as a second-order time function with three undetermined coefficients, that is, $v_1 (t) = \gamma_2 t^2 + \gamma_1 t + \gamma_0 =: \ddth_{1{\rm d}} (t)$. By substituting this into Eq. (\ref{eq3.01a}) and solving the terminal state, the target condition can be obtained as
\begin{eqnarray}
\bx_1 \left( T^- \right) &=& {\rm e}^{\bAs T} \bx_1 \left( 0^+ \right)
+ \int_{0^+}^{T^-} {\rm e}^{\bAs (T - \tau)} \bB v_1 (\tau) {\rm d}\tau \nonumber \\
&=& 
\left[
\begin{array}{c}
-\frac{\alpha}{2} + \frac{\gamma_2 T^4}{12} + \frac{\gamma_1 T^3}{6} + \frac{\gamma_0 T^2}{2} + \xi \dth_{1}^{\ast} T
\\
\frac{\gamma_2 T^3}{3} + \frac{\gamma_1 T^2}{2} + \gamma_0 T + \xi \dth_{1}^{\ast}
\end{array}
\right] 
\nonumber \\
&=& 
\left[
\begin{array}{c}
\frac{\alpha}{2}
\\
\dth_{1}^{\ast}
\end{array}
\right].
\label{eq3.13}
\end{eqnarray}
On the other hand, by considering the following linear approximation in Eq. (\ref{eq3.02}):
\begin{equation}
\sin \theta_1 (t) \approx \theta_1 (t) = 
-\frac{\alpha}{2} + \frac{\gamma_2 t^4}{12} + \frac{\gamma_1 t^3}{6} + \frac{\gamma_0 t^2}{2} + \xi \dth_{1}^{\ast} t,
\label{eq3.131}
\end{equation}
the approximate analytical solution and target condition for $J_1$ can be obtained as
\begin{eqnarray}
J_1 &\approx& \int_{0^+}^{T^-} \left(
\left( m L^2 + I_L \right) v_1 (\tau) - m g L \theta_1 (\tau)
\right) {\rm d}\tau \nonumber \\
&=& \frac{T}{120} \left(
2 \left( 20 (mL^2 + I_L) - mgL T^2 \right) T^2
\gamma_2
\right. \nonumber \\
& & + 5 \left( 12 (mL^2+I_L) - mgLT^2 \right) T \gamma_1 \nonumber \\
& & 
+ 20 \left( 6 (mL^2+I_L) - mgLT^2 \right) \gamma_0 \nonumber \\
& & \left.
+ 60 mgL \left( \alpha - \xi \dth_1^{\ast} T \right)
\right) = 0.
\label{eq3.135}
\end{eqnarray}
By solving Eqs. (\ref{eq3.13}) and (\ref{eq3.135}) for the coefficients, we obtain
\begin{eqnarray}
\gamma_2 &=& \frac{30 \dth_{1}^{\ast}}{mgLT^5}
\left(
12 \left( m L^2 + I_L \right) + m g L T^2
\right) \left( 1 - \xi \right), \\
\gamma_1 &=& -\frac{12}{mgLT^4}
\left(
30 \dth_{1}^{\ast} \left( m L^2 + I_L \right)\left( 1 - \xi \right)
+ mgLT \alpha \right. \nonumber \\
& &
\left.
+ m g L T^2 \dth_{1}^{\ast}
\left( 2 - 3 \xi \right)
\right), \\
\gamma_0 &=& \frac{1}{mgLT^3}
\left(
60 \dth_{1}^{\ast} \left( m L^2 + I_L \right)\left( 1 - \xi \right)
+ 6mgLT \alpha \right. \nonumber \\
& &
\left.
+ 3 m g L T^2 \dth_{1}^{\ast}
\left( 1 - 3 \xi \right)
\right).
\label{eq3.14}
\end{eqnarray}
With these coefficients, the stance-leg angle is controlled to follow the trajectory of Eq. (\ref{eq3.131}) and satisfies the target boundary conditions according to the method of CODC. Note that, however, since a linear approximation is used for the condition $J_1 = 0$, this is not satisfied in the nonlinear model.

%% file: sec4_revised.tex
\section{WHEEL GAIT GENERATION}

\subsection{Typical Steady Wheel Gait of Linearized Model}

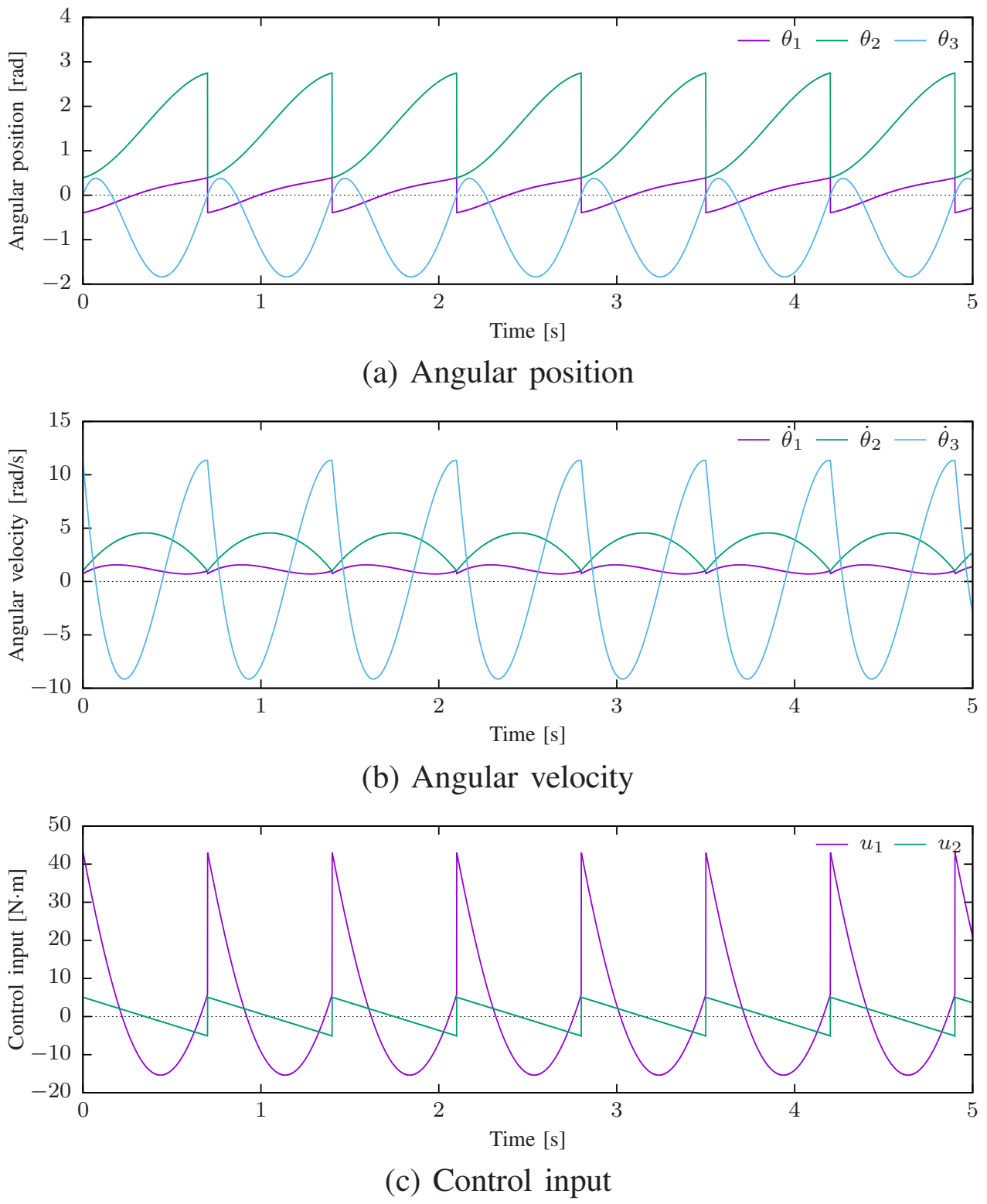
\begin{figure}[!b]
\vspace*{-2.0mm}
\centering
\footnotesize
\scalebox{0.67}{
\input{fig41a}
}\\
(a) Angular position\\
\smallskip
\scalebox{0.67}{
\input{fig41b}
}
(b) Angular velocity\\
\smallskip
\scalebox{0.67}{
\input{fig41c}
}
(c) Control input
\caption{Simulation results of steady wheel gait of linearized model}
\label{fig4.01}
\end{figure}

In this section, we first generate a steady wheel gait of the linearized model and then investigate its extension to the nonlinear model. The only nonlinear term in the robot equation of motion is $-mgL \sin \theta_1$ in Eq. (\ref{eq3.01a}), and the linearized model is obtained by approximating it as $-mgL \theta_1$. By using the linear approximation of Eq. (\ref{eq3.131}), the target initial angular velocity of the reaction wheel for the linearized model can be derived analytically from Eq. (\ref{eq3.09}) as
\begin{eqnarray}
\dth_{3}^{\ast} &=& - \frac{\dth_1^{\ast} 
\left(
m L \left( 60L + g T^2 \right) (1+\xi) + 60 I_L (3+\xi)
\right)
}{120 I_R} \nonumber \\
& & + \frac{I_L \pi}{I_R T} + \frac{m L \alpha \left( 10L + g T^2 \right)}{10 I_R T}.
\label{eq4.01}
\end{eqnarray}

First, we attempted to generate a steady wheel gait of the linearized model by setting $v_j(t)$ equal to the angular acceleration command signal $\ddth_{j{\rm d}}(t)$ alone. Although the walking motion could be generated for a few steps, it gradually deviated from the desired periodic motion. This deviation was attributed to the accumulation of small numerical errors associated with collisions. We then added PD feedback control terms to $v_j(t)$ as
\begin{equation}
v_j (t) = \ddth_{j{\rm d}} (t) + K_D \left(
\dth_{j{\rm d}} (t) - \dth_{j}
\right) + K_P \left(
\theta_{j{\rm d}} (t) - \theta_{j}
\right),
\label{eq4.02}
\end{equation}
where $K_D$ and $K_P$ are the derivative and proportional gains.

Fig. \ref{fig4.01} shows the simulation results of steady wheel gait generation of the linearized model with PD feedback control. The physical and control parameters were chosen as the values listed in Table \ref{table01}. Fig. \ref{fig4.01}(c) shows that both $u_1$ and $u_2$ take positive and negative values within each step, consistent with the zero-integral conditions imposed in the design. Figs. \ref{fig4.01}(a) and (b) show that the stance leg, swing leg, and reaction wheel exhibit periodic motions.

\begin{table}[!t]
\vspace*{2.0mm}
\caption{Physical and control parameters}
\label{table01}
\centering
\renewcommand{\arraystretch}{1.4}
\small
\begin{tabular}{ccc} \hline
$m_L$ & 1.0 & kg \\
$m_R$ & 1.0 & kg \\
$I_L$ & 0.25 & kg$\cdot$m$^2$ \\
$I_R$ & 0.25 & kg$\cdot$m$^2$ \\
$L$ & 1.0 & m \\ 
$T$ & 0.7 & s \\
$\alpha$ & $\frac{\pi}{4}$ & rad \\
$\xi$ & 0.729637 & - \\
\hline
\end{tabular} 
\hspace*{1.0mm}
\begin{tabular}{ccc} \hline
$\dth_1^*$ & 1.0 & rad/s \\
$\dth_3^*$ & 11.3499 & rad/s \\
$\beta_1$ & $-57.9427$ & rad/s$^3$ \\
$\beta_0$ & $20.2799$ & rad/s$^2$ \\
$\gamma_2$ & $87.5987$ & rad/s$^4$ \\
$\gamma_1$ & $-67.6173$ & rad/s$^3$ \\
$\gamma_0$ & $9.74452$ & rad/s$^2$ \\
$K_D$ & 100 & s$^{-1}$ \\
$K_P$ & 2500 & s$^{-2}$ \\ \hline
\end{tabular} 
\vspace*{-2.0mm}
\end{table}

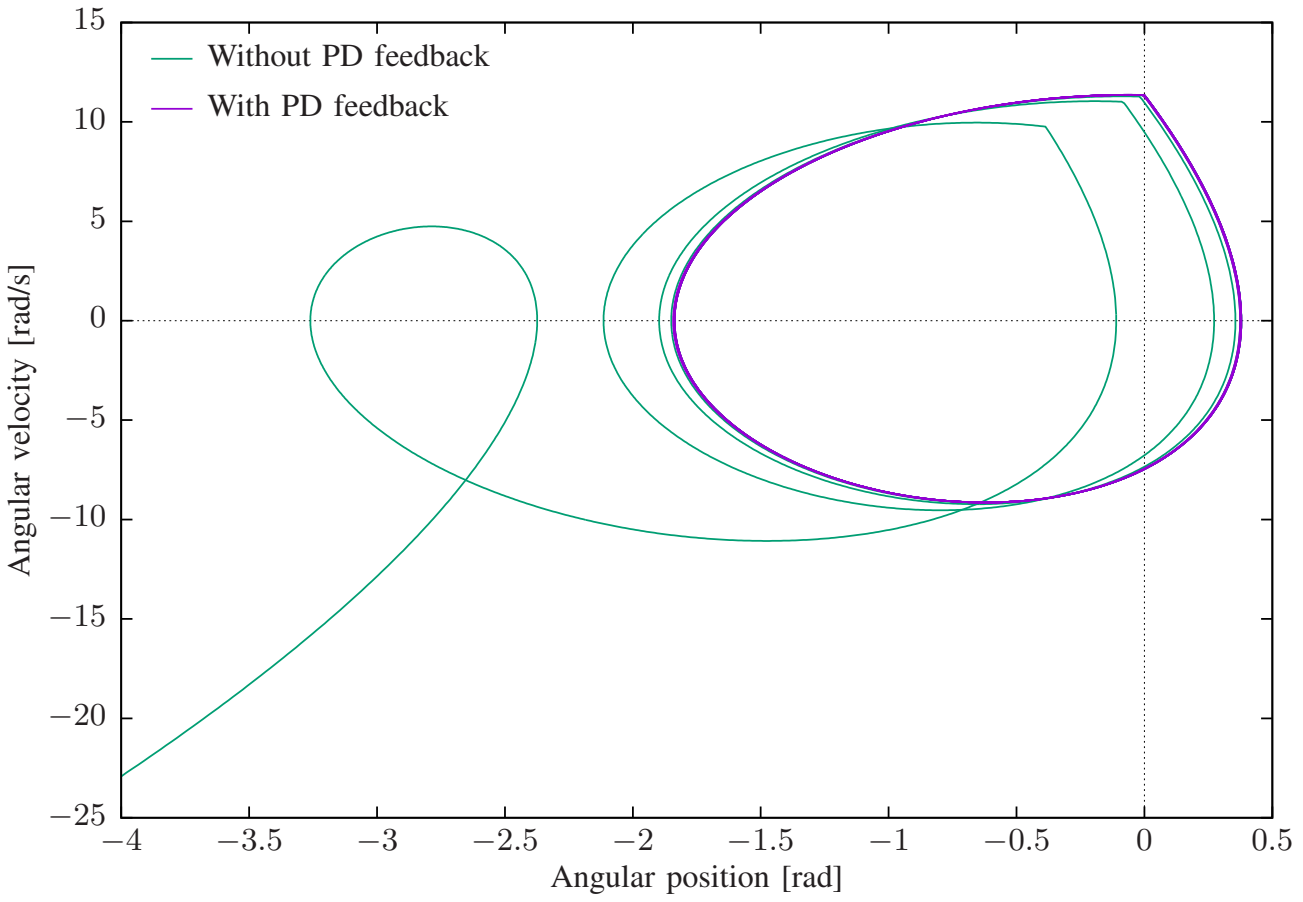
\begin{figure}[!b]
\vspace*{-1.0mm}
\centering
\small
\scalebox{0.67}{
\input{fig41d}
}\\
\vspace*{-1mm}
\caption{Phase-plane plot of generated motions of reaction wheel without and with PD feedback control}
\label{fig4.02}
\end{figure}

Fig. \ref{fig4.02} shows the phase-plane plot of the generated motions of the reaction wheel without and with PD feedback control. The results indicate that PD feedback control is effective in maintaining the desired periodic motion in the simulation. This does not imply asymptotic stability of the reaction-wheel dynamics.

\subsection{Extension to Nonlinear Model}

Based on the results of the linearized model, we now discuss steady wheel gait generation for the nonlinear model. For the prescribed swing-leg trajectory, the condition $J_2=0$ holds for both models, so the remaining problem is how to achieve $J_1=0$ in the nonlinear model. As suggested by $\bx_1 \left(T^-\right)$ in Eq. (\ref{eq3.13}), the stance-leg motion is regulated by two parameters, $T$ and $\dth_1^{\ast}$. We therefore investigate whether the condition $J_1=0$ can be achieved by adjusting these parameters in the nonlinear model. As shown below, the resulting steady step period can differ significantly from that of the linearized model.

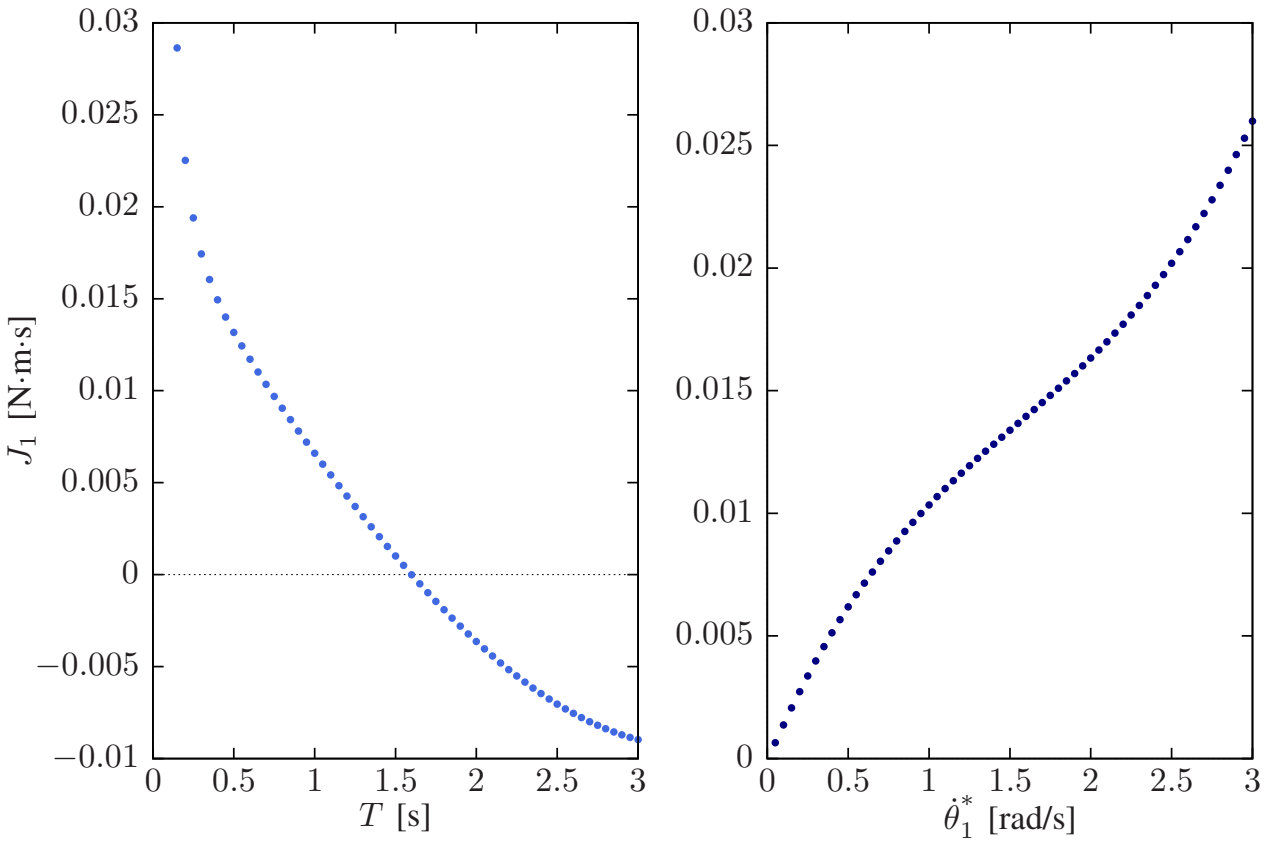
\begin{figure}[!t]
%\vspace*{1mm}
\centering
\hspace*{1mm}
\scalebox{0.64}{
\input{fig42}
}
\medskip
\caption{$J_1$ versus system parameters in nonlinear model}
\label{fig4.03}
\vspace*{-2mm}
\end{figure}

Fig. \ref{fig4.03} shows the numerical results of (a) $J_1$ with respect to $T$ where $\dth_1^{\ast}=1.0$ [rad/s], and (b) $J_1$ with respect to $\dth_1^{\ast}$ where $T=0.7$ [s]. As seen in (a), there is a solution for $T$ that achieves $J_1=0$. In (b), however, $J_1$ is positive throughout the investigated range of positive $\dth_1^{\ast}$, and no solution satisfying $J_1=0$ is found in this range. Based on this result, we focus on $T$ as a control parameter and investigate its effect on the nonlinear wheel gait.

First, we numerically generate the steady wheel gait of the nonlinear model with the target $T$ in Fig. \ref{fig4.03}(a). The value achieving $J_1=0$ was numerically identified as $T=1.5993$ [s]. The corresponding target initial and terminal angular velocity of the reaction wheel was numerically identified as $\dth_3^{\ast}=5.92375$ [rad/s] from Eq. (\ref{eq3.09}). These values differ substantially from those in Table \ref{table01}, indicating that a steady wheel gait of the nonlinear model can be generated under conditions significantly different from those for the linearized model. Fig. \ref{fig4.04} shows the simulation results of steady wheel gait generation of the nonlinear model with PD feedback control. The physical parameters, feedback gains, and target $\dth_1^{\ast}$ were chosen as the values listed in Table \ref{table01}, and the CODC coefficients were recalculated using the new value of $T$. The resulting steady gait has a step period more than twice that of the linearized model.

\begin{figure}[!t]
\vspace*{1mm}
\centering
\footnotesize
\scalebox{0.67}{
\input{fig43a}
}\\
(a) Angular position\\
\smallskip
\scalebox{0.67}{
\input{fig43b}
}
(b) Angular velocity\\
\smallskip
\scalebox{0.67}{
\input{fig43c}
}
(c) Control input
\caption{Simulation results of steady wheel gait of nonlinear model}
\label{fig4.04}
\bigskip
\centering
\footnotesize
\scalebox{0.67}{
\input{fig45}
}\\
\vspace*{-1mm}
\caption{$J_1$ with respect to $T$ for six values of $\dth_1^{\ast}$}
\label{fig4.05}
\vspace*{-2mm}
\end{figure}

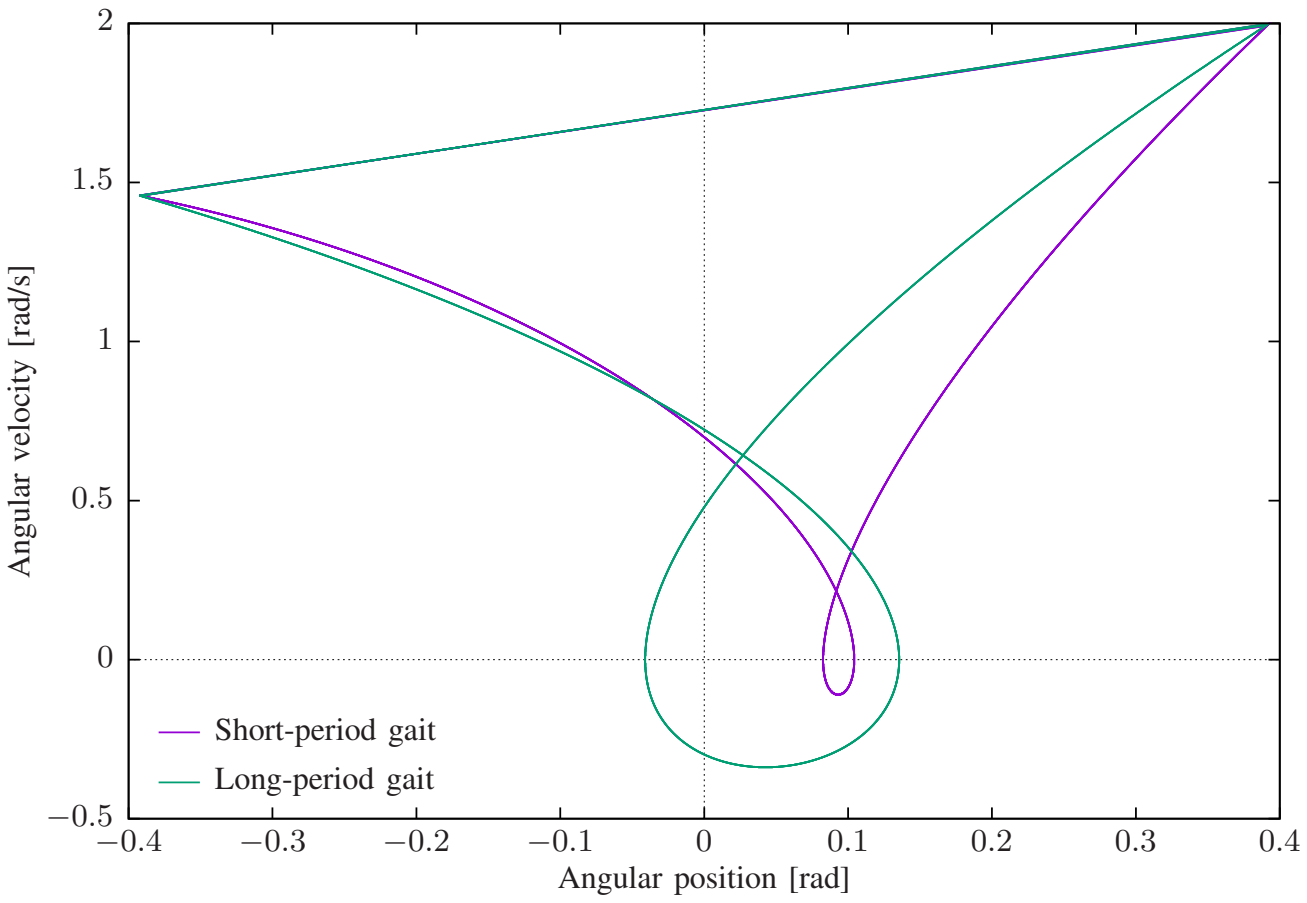
\begin{figure}[!t]
\vspace*{1mm}
\centering
\small
\scalebox{0.67}{
\input{fig46}
}\\
\vspace*{-1mm}
\caption{Phase-plane plot of generated steady stance-leg motions in short- and long-period gaits where $\dth_{1}^{\ast} = 2.0$ [rad/s]}
\label{fig4.06}
\end{figure}

Fig. \ref{fig4.05} shows the numerical results of $J_1$ with respect to $T$ for six values of $\dth_1^{\ast}$. Over the investigated range of $T$, $J_1$ decreases monotonically for $\dth_1^{\ast}=0.5$ and $1.0$ [rad/s], whereas for the investigated values of $\dth_1^{\ast}$ of $1.5$ [rad/s] or greater, $J_1$ first decreases, reaches a minimum, and then increases. In particular, for $\dth_1^{\ast}=2.0$ [rad/s], two solutions for $T$ satisfying $J_1=0$ were numerically identified as $T=1.38566$ and $2.06523$ [s]. Hereinafter, the steady wheel gaits with the shorter and longer settling times are referred to as the short-period and long-period gaits, respectively. Fig. \ref{fig4.06} shows the phase-plane plot of the generated stance-leg motions in these two gaits. In each case, the stance leg starts from the target initial state and reaches the target terminal state, but its rotational motion is temporarily reversed during the single-limb support phase. These results suggest that increasing the target angular velocity can make it difficult to generate a smooth forward wheel gait with the present control design. This reversal is likely attributable to the need to decelerate the stance leg to satisfy the prescribed boundary conditions over the relatively long settling time.

\subsection{Discussion}

In certain collisionless or stealth walking gaits \cite{Gomes,Chyou,AROB,MUBO}, in which stance-leg exchange is achieved without impact-induced state jumps, spatio-temporal (time-reversal) symmetry can be achieved in the leg-motion trajectories and control inputs. In limit cycle walking that includes collisions, however, the velocity jumps at impact can disrupt such symmetry, which complicates gait generation.

In this paper, we designed the leg motions based on the method of CODC using the minimum number of undetermined coefficients. It is also worth considering alternative trajectory designs to reduce the discrepancy between the linearized and nonlinear models. For a given prescribed stance-leg trajectory, the discrepancy in $J_1$ arises from the difference between the gravitational terms of the nonlinear and linearized models when integrated over one step. One possible direction for future work is to investigate alternative designs of the angular acceleration command signal $v_1(t)=\ddth_{1{\rm d}}(t)$, including lower-order functions of time with appropriately modified design conditions.

The energy efficiency of the generated gait can be evaluated using specific resistance (SR) \cite{JRM,AROB}, which represents the energy consumed per unit weight and per unit distance traveled. The values of SR for the linearized gait in Fig. \ref{fig4.01} and the nonlinear gait in Fig. \ref{fig4.04} were $2.63507$ and $0.604663$ [-], respectively. The latter gait is more energy efficient according to this measure, indicating a trade-off between walking speed and energy efficiency in these two examples. The comparatively slow gait of the nonlinear model is accompanied by reduced control input magnitudes and a lower SR.

\section{CONCLUSION AND FUTURE WORK}

In this paper, we investigated the method for generating a steady wheel gait of the planar X-shaped walker with a reaction wheel, and numerically showed that the nonlinear model can generate a steady wheel gait but the resultant step period of it was found to be very long and significantly different from that of the linearized model. In order to eliminate this gap and generate a high-speed nonlinear wheel gait, we should investigate methods of generating stance-leg motion other than CODC in the future.

Although we limited our discussion to the problem of generating a steady wheel gait in this paper, it is also necessary to consider asymptotically stable wheel gaits with more relaxed boundary conditions. Furthermore, we should investigate extension to the problems of climbing stairs and walking on uneven terrain by making full use of the features of the wheel gait.

%% file: fig41a.tex
% GNUPLOT: LaTeX picture with Postscript
\begingroup
  \makeatletter
  \providecommand\color[2][]{%
    \GenericError{(gnuplot) \space\space\space\@spaces}{%
      Package color not loaded in conjunction with
      terminal option `colourtext'%
    }{See the gnuplot documentation for explanation.%
    }{Either use 'blacktext' in gnuplot or load the package
      color.sty in LaTeX.}%
    \renewcommand\color[2][]{}%
  }%
  \providecommand\includegraphics[2][]{%
    \GenericError{(gnuplot) \space\space\space\@spaces}{%
      Package graphicx or graphics not loaded%
    }{See the gnuplot documentation for explanation.%
    }{The gnuplot epslatex terminal needs graphicx.sty or graphics.sty.}%
    \renewcommand\includegraphics[2][]{}%
  }%
  \providecommand\rotatebox[2]{#2}%
  \@ifundefined{ifGPcolor}{%
    \newif\ifGPcolor
    \GPcolortrue
  }{}%
  \@ifundefined{ifGPblacktext}{%
    \newif\ifGPblacktext
    \GPblacktexttrue
  }{}%
  % define a \g@addto@macro without @ in the name:
  \let\gplgaddtomacro\g@addto@macro
  % define empty templates for all commands taking text:
  \gdef\gplbacktext{}%
  \gdef\gplfronttext{}%
  \makeatother
  \ifGPblacktext
    % no textcolor at all
    \def\colorrgb#1{}%
    \def\colorgray#1{}%
  \else
    % gray or color?
    \ifGPcolor
      \def\colorrgb#1{\color[rgb]{#1}}%
      \def\colorgray#1{\color[gray]{#1}}%
      \expandafter\def\csname LTw\endcsname{\color{white}}%
      \expandafter\def\csname LTb\endcsname{\color{black}}%
      \expandafter\def\csname LTa\endcsname{\color{black}}%
      \expandafter\def\csname LT0\endcsname{\color[rgb]{1,0,0}}%
      \expandafter\def\csname LT1\endcsname{\color[rgb]{0,1,0}}%
      \expandafter\def\csname LT2\endcsname{\color[rgb]{0,0,1}}%
      \expandafter\def\csname LT3\endcsname{\color[rgb]{1,0,1}}%
      \expandafter\def\csname LT4\endcsname{\color[rgb]{0,1,1}}%
      \expandafter\def\csname LT5\endcsname{\color[rgb]{1,1,0}}%
      \expandafter\def\csname LT6\endcsname{\color[rgb]{0,0,0}}%
      \expandafter\def\csname LT7\endcsname{\color[rgb]{1,0.3,0}}%
      \expandafter\def\csname LT8\endcsname{\color[rgb]{0.5,0.5,0.5}}%
    \else
      % gray
      \def\colorrgb#1{\color{black}}%
      \def\colorgray#1{\color[gray]{#1}}%
      \expandafter\def\csname LTw\endcsname{\color{white}}%
      \expandafter\def\csname LTb\endcsname{\color{black}}%
      \expandafter\def\csname LTa\endcsname{\color{black}}%
      \expandafter\def\csname LT0\endcsname{\color{black}}%
      \expandafter\def\csname LT1\endcsname{\color{black}}%
      \expandafter\def\csname LT2\endcsname{\color{black}}%
      \expandafter\def\csname LT3\endcsname{\color{black}}%
      \expandafter\def\csname LT4\endcsname{\color{black}}%
      \expandafter\def\csname LT5\endcsname{\color{black}}%
      \expandafter\def\csname LT6\endcsname{\color{black}}%
      \expandafter\def\csname LT7\endcsname{\color{black}}%
      \expandafter\def\csname LT8\endcsname{\color{black}}%
    \fi
  \fi
    \setlength{\unitlength}{0.0500bp}%
    \ifx\gptboxheight\undefined%
      \newlength{\gptboxheight}%
      \newlength{\gptboxwidth}%
      \newsavebox{\gptboxtext}%
    \fi%
    \setlength{\fboxrule}{0.5pt}%
    \setlength{\fboxsep}{1pt}%
    \definecolor{tbcol}{rgb}{1,1,1}%
\begin{picture}(7200.00,2520.00)%
    \gplgaddtomacro\gplbacktext{%
      \csname LTb\endcsname%%
      \put(504,448){\makebox(0,0)[r]{\strut{}$-2$}}%
      \put(504,770){\makebox(0,0)[r]{\strut{}$-1$}}%
      \put(504,1092){\makebox(0,0)[r]{\strut{}$0$}}%
      \put(504,1414){\makebox(0,0)[r]{\strut{}$1$}}%
      \put(504,1736){\makebox(0,0)[r]{\strut{}$2$}}%
      \put(504,2058){\makebox(0,0)[r]{\strut{}$3$}}%
      \put(504,2380){\makebox(0,0)[r]{\strut{}$4$}}%
      \put(588,308){\makebox(0,0){\strut{}$0$}}%
      \put(1877,308){\makebox(0,0){\strut{}$1$}}%
      \put(3165,308){\makebox(0,0){\strut{}$2$}}%
      \put(4454,308){\makebox(0,0){\strut{}$3$}}%
      \put(5742,308){\makebox(0,0){\strut{}$4$}}%
      \put(7031,308){\makebox(0,0){\strut{}$5$}}%
    }%
    \gplgaddtomacro\gplfronttext{%
      \csname LTb\endcsname%%
      \put(119,1414){\rotatebox{-270}{\makebox(0,0){\strut{}Angular position [rad]}}}%
      \put(3809,98){\makebox(0,0){\strut{}Time [s]}}%
      \csname LTb\endcsname%%
      \put(5645,2212){\makebox(0,0)[l]{\strut{}$\theta_1$}}%
      \csname LTb\endcsname%%
      \put(6212,2212){\makebox(0,0)[l]{\strut{}$\theta_2$}}%
      \csname LTb\endcsname%%
      \put(6779,2212){\makebox(0,0)[l]{\strut{}$\theta_3$}}%
    }%
    \gplbacktext
    \put(0,0){\includegraphics[width={360.00bp},height={126.00bp}]{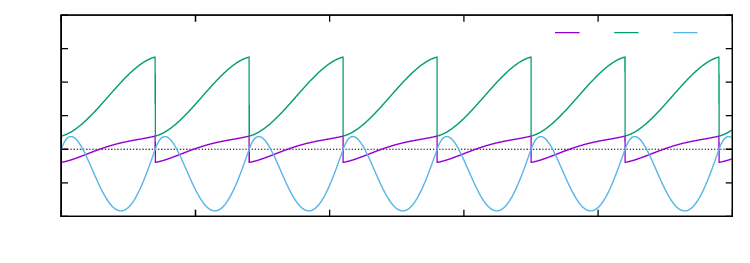}}%
    \gplfronttext
  \end{picture}%
\endgroup

%% file: fig41b.tex
% GNUPLOT: LaTeX picture with Postscript
\begingroup
  \makeatletter
  \providecommand\color[2][]{%
    \GenericError{(gnuplot) \space\space\space\@spaces}{%
      Package color not loaded in conjunction with
      terminal option `colourtext'%
    }{See the gnuplot documentation for explanation.%
    }{Either use 'blacktext' in gnuplot or load the package
      color.sty in LaTeX.}%
    \renewcommand\color[2][]{}%
  }%
  \providecommand\includegraphics[2][]{%
    \GenericError{(gnuplot) \space\space\space\@spaces}{%
      Package graphicx or graphics not loaded%
    }{See the gnuplot documentation for explanation.%
    }{The gnuplot epslatex terminal needs graphicx.sty or graphics.sty.}%
    \renewcommand\includegraphics[2][]{}%
  }%
  \providecommand\rotatebox[2]{#2}%
  \@ifundefined{ifGPcolor}{%
    \newif\ifGPcolor
    \GPcolortrue
  }{}%
  \@ifundefined{ifGPblacktext}{%
    \newif\ifGPblacktext
    \GPblacktexttrue
  }{}%
  % define a \g@addto@macro without @ in the name:
  \let\gplgaddtomacro\g@addto@macro
  % define empty templates for all commands taking text:
  \gdef\gplbacktext{}%
  \gdef\gplfronttext{}%
  \makeatother
  \ifGPblacktext
    % no textcolor at all
    \def\colorrgb#1{}%
    \def\colorgray#1{}%
  \else
    % gray or color?
    \ifGPcolor
      \def\colorrgb#1{\color[rgb]{#1}}%
      \def\colorgray#1{\color[gray]{#1}}%
      \expandafter\def\csname LTw\endcsname{\color{white}}%
      \expandafter\def\csname LTb\endcsname{\color{black}}%
      \expandafter\def\csname LTa\endcsname{\color{black}}%
      \expandafter\def\csname LT0\endcsname{\color[rgb]{1,0,0}}%
      \expandafter\def\csname LT1\endcsname{\color[rgb]{0,1,0}}%
      \expandafter\def\csname LT2\endcsname{\color[rgb]{0,0,1}}%
      \expandafter\def\csname LT3\endcsname{\color[rgb]{1,0,1}}%
      \expandafter\def\csname LT4\endcsname{\color[rgb]{0,1,1}}%
      \expandafter\def\csname LT5\endcsname{\color[rgb]{1,1,0}}%
      \expandafter\def\csname LT6\endcsname{\color[rgb]{0,0,0}}%
      \expandafter\def\csname LT7\endcsname{\color[rgb]{1,0.3,0}}%
      \expandafter\def\csname LT8\endcsname{\color[rgb]{0.5,0.5,0.5}}%
    \else
      % gray
      \def\colorrgb#1{\color{black}}%
      \def\colorgray#1{\color[gray]{#1}}%
      \expandafter\def\csname LTw\endcsname{\color{white}}%
      \expandafter\def\csname LTb\endcsname{\color{black}}%
      \expandafter\def\csname LTa\endcsname{\color{black}}%
      \expandafter\def\csname LT0\endcsname{\color{black}}%
      \expandafter\def\csname LT1\endcsname{\color{black}}%
      \expandafter\def\csname LT2\endcsname{\color{black}}%
      \expandafter\def\csname LT3\endcsname{\color{black}}%
      \expandafter\def\csname LT4\endcsname{\color{black}}%
      \expandafter\def\csname LT5\endcsname{\color{black}}%
      \expandafter\def\csname LT6\endcsname{\color{black}}%
      \expandafter\def\csname LT7\endcsname{\color{black}}%
      \expandafter\def\csname LT8\endcsname{\color{black}}%
    \fi
  \fi
    \setlength{\unitlength}{0.0500bp}%
    \ifx\gptboxheight\undefined%
      \newlength{\gptboxheight}%
      \newlength{\gptboxwidth}%
      \newsavebox{\gptboxtext}%
    \fi%
    \setlength{\fboxrule}{0.5pt}%
    \setlength{\fboxsep}{1pt}%
    \definecolor{tbcol}{rgb}{1,1,1}%
\begin{picture}(7200.00,2520.00)%
    \gplgaddtomacro\gplbacktext{%
      \csname LTb\endcsname%%
      \put(504,448){\makebox(0,0)[r]{\strut{}$-10$}}%
      \put(504,834){\makebox(0,0)[r]{\strut{}$-5$}}%
      \put(504,1221){\makebox(0,0)[r]{\strut{}$0$}}%
      \put(504,1607){\makebox(0,0)[r]{\strut{}$5$}}%
      \put(504,1994){\makebox(0,0)[r]{\strut{}$10$}}%
      \put(504,2380){\makebox(0,0)[r]{\strut{}$15$}}%
      \put(588,308){\makebox(0,0){\strut{}$0$}}%
      \put(1877,308){\makebox(0,0){\strut{}$1$}}%
      \put(3165,308){\makebox(0,0){\strut{}$2$}}%
      \put(4454,308){\makebox(0,0){\strut{}$3$}}%
      \put(5742,308){\makebox(0,0){\strut{}$4$}}%
      \put(7031,308){\makebox(0,0){\strut{}$5$}}%
    }%
    \gplgaddtomacro\gplfronttext{%
      \csname LTb\endcsname%%
      \put(119,1414){\rotatebox{-270}{\makebox(0,0){\strut{}Angular velocity [rad/s]}}}%
      \put(3809,98){\makebox(0,0){\strut{}Time [s]}}%
      \csname LTb\endcsname%%
      \put(5645,2247){\makebox(0,0)[l]{\strut{}$\dth_1$}}%
      \csname LTb\endcsname%%
      \put(6212,2247){\makebox(0,0)[l]{\strut{}$\dth_2$}}%
      \csname LTb\endcsname%%
      \put(6779,2247){\makebox(0,0)[l]{\strut{}$\dth_3$}}%
    }%
    \gplbacktext
    \put(0,0){\includegraphics[width={360.00bp},height={126.00bp}]{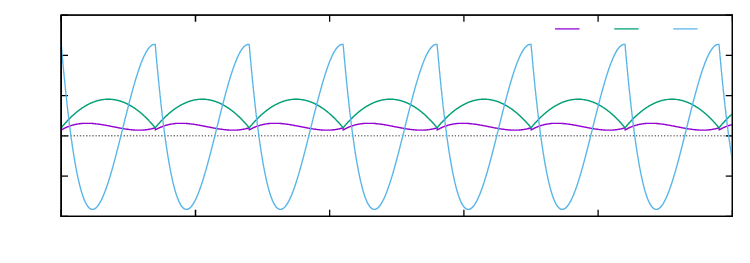}}%
    \gplfronttext
  \end{picture}%
\endgroup

%% file: fig41c.tex
% GNUPLOT: LaTeX picture with Postscript
\begingroup
  \makeatletter
  \providecommand\color[2][]{%
    \GenericError{(gnuplot) \space\space\space\@spaces}{%
      Package color not loaded in conjunction with
      terminal option `colourtext'%
    }{See the gnuplot documentation for explanation.%
    }{Either use 'blacktext' in gnuplot or load the package
      color.sty in LaTeX.}%
    \renewcommand\color[2][]{}%
  }%
  \providecommand\includegraphics[2][]{%
    \GenericError{(gnuplot) \space\space\space\@spaces}{%
      Package graphicx or graphics not loaded%
    }{See the gnuplot documentation for explanation.%
    }{The gnuplot epslatex terminal needs graphicx.sty or graphics.sty.}%
    \renewcommand\includegraphics[2][]{}%
  }%
  \providecommand\rotatebox[2]{#2}%
  \@ifundefined{ifGPcolor}{%
    \newif\ifGPcolor
    \GPcolortrue
  }{}%
  \@ifundefined{ifGPblacktext}{%
    \newif\ifGPblacktext
    \GPblacktexttrue
  }{}%
  % define a \g@addto@macro without @ in the name:
  \let\gplgaddtomacro\g@addto@macro
  % define empty templates for all commands taking text:
  \gdef\gplbacktext{}%
  \gdef\gplfronttext{}%
  \makeatother
  \ifGPblacktext
    % no textcolor at all
    \def\colorrgb#1{}%
    \def\colorgray#1{}%
  \else
    % gray or color?
    \ifGPcolor
      \def\colorrgb#1{\color[rgb]{#1}}%
      \def\colorgray#1{\color[gray]{#1}}%
      \expandafter\def\csname LTw\endcsname{\color{white}}%
      \expandafter\def\csname LTb\endcsname{\color{black}}%
      \expandafter\def\csname LTa\endcsname{\color{black}}%
      \expandafter\def\csname LT0\endcsname{\color[rgb]{1,0,0}}%
      \expandafter\def\csname LT1\endcsname{\color[rgb]{0,1,0}}%
      \expandafter\def\csname LT2\endcsname{\color[rgb]{0,0,1}}%
      \expandafter\def\csname LT3\endcsname{\color[rgb]{1,0,1}}%
      \expandafter\def\csname LT4\endcsname{\color[rgb]{0,1,1}}%
      \expandafter\def\csname LT5\endcsname{\color[rgb]{1,1,0}}%
      \expandafter\def\csname LT6\endcsname{\color[rgb]{0,0,0}}%
      \expandafter\def\csname LT7\endcsname{\color[rgb]{1,0.3,0}}%
      \expandafter\def\csname LT8\endcsname{\color[rgb]{0.5,0.5,0.5}}%
    \else
      % gray
      \def\colorrgb#1{\color{black}}%
      \def\colorgray#1{\color[gray]{#1}}%
      \expandafter\def\csname LTw\endcsname{\color{white}}%
      \expandafter\def\csname LTb\endcsname{\color{black}}%
      \expandafter\def\csname LTa\endcsname{\color{black}}%
      \expandafter\def\csname LT0\endcsname{\color{black}}%
      \expandafter\def\csname LT1\endcsname{\color{black}}%
      \expandafter\def\csname LT2\endcsname{\color{black}}%
      \expandafter\def\csname LT3\endcsname{\color{black}}%
      \expandafter\def\csname LT4\endcsname{\color{black}}%
      \expandafter\def\csname LT5\endcsname{\color{black}}%
      \expandafter\def\csname LT6\endcsname{\color{black}}%
      \expandafter\def\csname LT7\endcsname{\color{black}}%
      \expandafter\def\csname LT8\endcsname{\color{black}}%
    \fi
  \fi
    \setlength{\unitlength}{0.0500bp}%
    \ifx\gptboxheight\undefined%
      \newlength{\gptboxheight}%
      \newlength{\gptboxwidth}%
      \newsavebox{\gptboxtext}%
    \fi%
    \setlength{\fboxrule}{0.5pt}%
    \setlength{\fboxsep}{1pt}%
    \definecolor{tbcol}{rgb}{1,1,1}%
\begin{picture}(7200.00,2520.00)%
    \gplgaddtomacro\gplbacktext{%
      \csname LTb\endcsname%%
      \put(504,448){\makebox(0,0)[r]{\strut{}$-20$}}%
      \put(504,724){\makebox(0,0)[r]{\strut{}$-10$}}%
      \put(504,1000){\makebox(0,0)[r]{\strut{}$0$}}%
      \put(504,1276){\makebox(0,0)[r]{\strut{}$10$}}%
      \put(504,1552){\makebox(0,0)[r]{\strut{}$20$}}%
      \put(504,1828){\makebox(0,0)[r]{\strut{}$30$}}%
      \put(504,2104){\makebox(0,0)[r]{\strut{}$40$}}%
      \put(504,2380){\makebox(0,0)[r]{\strut{}$50$}}%
      \put(588,308){\makebox(0,0){\strut{}$0$}}%
      \put(1877,308){\makebox(0,0){\strut{}$1$}}%
      \put(3165,308){\makebox(0,0){\strut{}$2$}}%
      \put(4454,308){\makebox(0,0){\strut{}$3$}}%
      \put(5742,308){\makebox(0,0){\strut{}$4$}}%
      \put(7031,308){\makebox(0,0){\strut{}$5$}}%
    }%
    \gplgaddtomacro\gplfronttext{%
      \csname LTb\endcsname%%
      \put(119,1414){\rotatebox{-270}{\makebox(0,0){\strut{}Control input [N$\cdot$m]}}}%
      \put(3809,98){\makebox(0,0){\strut{}Time [s]}}%
      \csname LTb\endcsname%%
      \put(6212,2247){\makebox(0,0)[l]{\strut{}$u_1$}}%
      \csname LTb\endcsname%%
      \put(6779,2247){\makebox(0,0)[l]{\strut{}$u_2$}}%
    }%
    \gplbacktext
    \put(0,0){\includegraphics[width={360.00bp},height={126.00bp}]{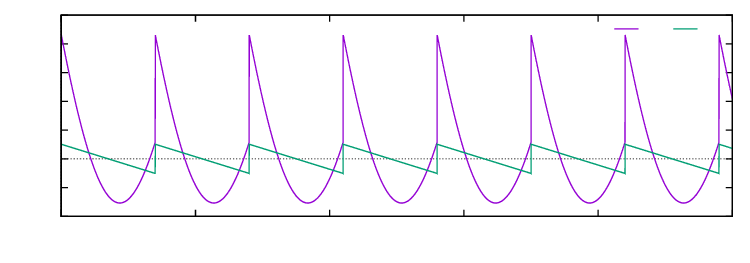}}%
    \gplfronttext
  \end{picture}%
\endgroup

%% file: fig41d.tex
% GNUPLOT: LaTeX picture with Postscript
\begingroup
  \makeatletter
  \providecommand\color[2][]{%
    \GenericError{(gnuplot) \space\space\space\@spaces}{%
      Package color not loaded in conjunction with
      terminal option `colourtext'%
    }{See the gnuplot documentation for explanation.%
    }{Either use 'blacktext' in gnuplot or load the package
      color.sty in LaTeX.}%
    \renewcommand\color[2][]{}%
  }%
  \providecommand\includegraphics[2][]{%
    \GenericError{(gnuplot) \space\space\space\@spaces}{%
      Package graphicx or graphics not loaded%
    }{See the gnuplot documentation for explanation.%
    }{The gnuplot epslatex terminal needs graphicx.sty or graphics.sty.}%
    \renewcommand\includegraphics[2][]{}%
  }%
  \providecommand\rotatebox[2]{#2}%
  \@ifundefined{ifGPcolor}{%
    \newif\ifGPcolor
    \GPcolortrue
  }{}%
  \@ifundefined{ifGPblacktext}{%
    \newif\ifGPblacktext
    \GPblacktexttrue
  }{}%
  % define a \g@addto@macro without @ in the name:
  \let\gplgaddtomacro\g@addto@macro
  % define empty templates for all commands taking text:
  \gdef\gplbacktext{}%
  \gdef\gplfronttext{}%
  \makeatother
  \ifGPblacktext
    % no textcolor at all
    \def\colorrgb#1{}%
    \def\colorgray#1{}%
  \else
    % gray or color?
    \ifGPcolor
      \def\colorrgb#1{\color[rgb]{#1}}%
      \def\colorgray#1{\color[gray]{#1}}%
      \expandafter\def\csname LTw\endcsname{\color{white}}%
      \expandafter\def\csname LTb\endcsname{\color{black}}%
      \expandafter\def\csname LTa\endcsname{\color{black}}%
      \expandafter\def\csname LT0\endcsname{\color[rgb]{1,0,0}}%
      \expandafter\def\csname LT1\endcsname{\color[rgb]{0,1,0}}%
      \expandafter\def\csname LT2\endcsname{\color[rgb]{0,0,1}}%
      \expandafter\def\csname LT3\endcsname{\color[rgb]{1,0,1}}%
      \expandafter\def\csname LT4\endcsname{\color[rgb]{0,1,1}}%
      \expandafter\def\csname LT5\endcsname{\color[rgb]{1,1,0}}%
      \expandafter\def\csname LT6\endcsname{\color[rgb]{0,0,0}}%
      \expandafter\def\csname LT7\endcsname{\color[rgb]{1,0.3,0}}%
      \expandafter\def\csname LT8\endcsname{\color[rgb]{0.5,0.5,0.5}}%
    \else
      % gray
      \def\colorrgb#1{\color{black}}%
      \def\colorgray#1{\color[gray]{#1}}%
      \expandafter\def\csname LTw\endcsname{\color{white}}%
      \expandafter\def\csname LTb\endcsname{\color{black}}%
      \expandafter\def\csname LTa\endcsname{\color{black}}%
      \expandafter\def\csname LT0\endcsname{\color{black}}%
      \expandafter\def\csname LT1\endcsname{\color{black}}%
      \expandafter\def\csname LT2\endcsname{\color{black}}%
      \expandafter\def\csname LT3\endcsname{\color{black}}%
      \expandafter\def\csname LT4\endcsname{\color{black}}%
      \expandafter\def\csname LT5\endcsname{\color{black}}%
      \expandafter\def\csname LT6\endcsname{\color{black}}%
      \expandafter\def\csname LT7\endcsname{\color{black}}%
      \expandafter\def\csname LT8\endcsname{\color{black}}%
    \fi
  \fi
    \setlength{\unitlength}{0.0500bp}%
    \ifx\gptboxheight\undefined%
      \newlength{\gptboxheight}%
      \newlength{\gptboxwidth}%
      \newsavebox{\gptboxtext}%
    \fi%
    \setlength{\fboxrule}{0.5pt}%
    \setlength{\fboxsep}{1pt}%
    \definecolor{tbcol}{rgb}{1,1,1}%
\begin{picture}(7200.00,5040.00)%
    \gplgaddtomacro\gplbacktext{%
      \csname LTb\endcsname%%
      \put(504,448){\makebox(0,0)[r]{\strut{}$-25$}}%
      \put(504,1004){\makebox(0,0)[r]{\strut{}$-20$}}%
      \put(504,1561){\makebox(0,0)[r]{\strut{}$-15$}}%
      \put(504,2117){\makebox(0,0)[r]{\strut{}$-10$}}%
      \put(504,2674){\makebox(0,0)[r]{\strut{}$-5$}}%
      \put(504,3230){\makebox(0,0)[r]{\strut{}$0$}}%
      \put(504,3786){\makebox(0,0)[r]{\strut{}$5$}}%
      \put(504,4343){\makebox(0,0)[r]{\strut{}$10$}}%
      \put(504,4899){\makebox(0,0)[r]{\strut{}$15$}}%
      \put(588,308){\makebox(0,0){\strut{}$-4$}}%
      \put(1304,308){\makebox(0,0){\strut{}$-3.5$}}%
      \put(2020,308){\makebox(0,0){\strut{}$-3$}}%
      \put(2736,308){\makebox(0,0){\strut{}$-2.5$}}%
      \put(3452,308){\makebox(0,0){\strut{}$-2$}}%
      \put(4167,308){\makebox(0,0){\strut{}$-1.5$}}%
      \put(4883,308){\makebox(0,0){\strut{}$-1$}}%
      \put(5599,308){\makebox(0,0){\strut{}$-0.5$}}%
      \put(6315,308){\makebox(0,0){\strut{}$0$}}%
      \put(7031,308){\makebox(0,0){\strut{}$0.5$}}%
    }%
    \gplgaddtomacro\gplfronttext{%
      \csname LTb\endcsname%%
      \put(35,2673){\rotatebox{-270}{\makebox(0,0){\strut{}Angular velocity [rad/s]}}}%
      \put(3809,98){\makebox(0,0){\strut{}Angular position [rad]}}%
      \csname LTb\endcsname%%
      \put(1071,4696){\makebox(0,0)[l]{\strut{}Without PD feedback}}%
      \csname LTb\endcsname%%
      \put(1071,4416){\makebox(0,0)[l]{\strut{}With PD feedback}}%
    }%
    \gplbacktext
    \put(0,0){\includegraphics[width={360.00bp},height={252.00bp}]{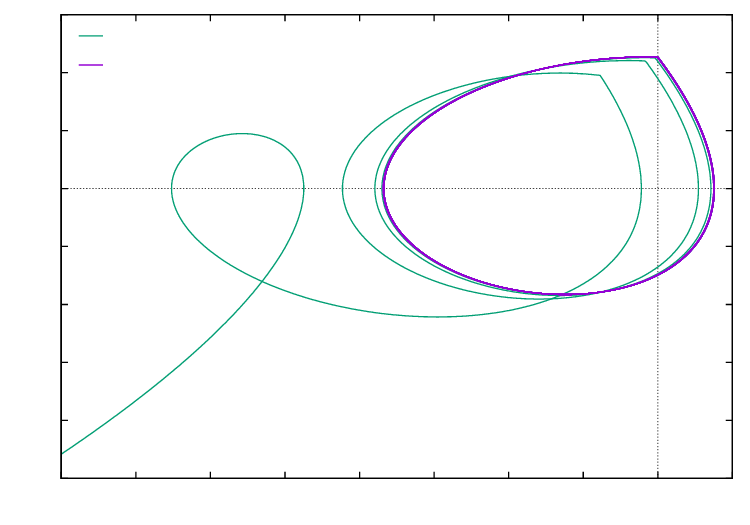}}%
    \gplfronttext
  \end{picture}%
\endgroup

%% file: fig42.tex
% GNUPLOT: LaTeX picture with Postscript
\begingroup
  \makeatletter
  \providecommand\color[2][]{%
    \GenericError{(gnuplot) \space\space\space\@spaces}{%
      Package color not loaded in conjunction with
      terminal option `colourtext'%
    }{See the gnuplot documentation for explanation.%
    }{Either use 'blacktext' in gnuplot or load the package
      color.sty in LaTeX.}%
    \renewcommand\color[2][]{}%
  }%
  \providecommand\includegraphics[2][]{%
    \GenericError{(gnuplot) \space\space\space\@spaces}{%
      Package graphicx or graphics not loaded%
    }{See the gnuplot documentation for explanation.%
    }{The gnuplot epslatex terminal needs graphicx.sty or graphics.sty.}%
    \renewcommand\includegraphics[2][]{}%
  }%
  \providecommand\rotatebox[2]{#2}%
  \@ifundefined{ifGPcolor}{%
    \newif\ifGPcolor
    \GPcolortrue
  }{}%
  \@ifundefined{ifGPblacktext}{%
    \newif\ifGPblacktext
    \GPblacktexttrue
  }{}%
  % define a \g@addto@macro without @ in the name:
  \let\gplgaddtomacro\g@addto@macro
  % define empty templates for all commands taking text:
  \gdef\gplbacktext{}%
  \gdef\gplfronttext{}%
  \makeatother
  \ifGPblacktext
    % no textcolor at all
    \def\colorrgb#1{}%
    \def\colorgray#1{}%
  \else
    % gray or color?
    \ifGPcolor
      \def\colorrgb#1{\color[rgb]{#1}}%
      \def\colorgray#1{\color[gray]{#1}}%
      \expandafter\def\csname LTw\endcsname{\color{white}}%
      \expandafter\def\csname LTb\endcsname{\color{black}}%
      \expandafter\def\csname LTa\endcsname{\color{black}}%
      \expandafter\def\csname LT0\endcsname{\color[rgb]{1,0,0}}%
      \expandafter\def\csname LT1\endcsname{\color[rgb]{0,1,0}}%
      \expandafter\def\csname LT2\endcsname{\color[rgb]{0,0,1}}%
      \expandafter\def\csname LT3\endcsname{\color[rgb]{1,0,1}}%
      \expandafter\def\csname LT4\endcsname{\color[rgb]{0,1,1}}%
      \expandafter\def\csname LT5\endcsname{\color[rgb]{1,1,0}}%
      \expandafter\def\csname LT6\endcsname{\color[rgb]{0,0,0}}%
      \expandafter\def\csname LT7\endcsname{\color[rgb]{1,0.3,0}}%
      \expandafter\def\csname LT8\endcsname{\color[rgb]{0.5,0.5,0.5}}%
    \else
      % gray
      \def\colorrgb#1{\color{black}}%
      \def\colorgray#1{\color[gray]{#1}}%
      \expandafter\def\csname LTw\endcsname{\color{white}}%
      \expandafter\def\csname LTb\endcsname{\color{black}}%
      \expandafter\def\csname LTa\endcsname{\color{black}}%
      \expandafter\def\csname LT0\endcsname{\color{black}}%
      \expandafter\def\csname LT1\endcsname{\color{black}}%
      \expandafter\def\csname LT2\endcsname{\color{black}}%
      \expandafter\def\csname LT3\endcsname{\color{black}}%
      \expandafter\def\csname LT4\endcsname{\color{black}}%
      \expandafter\def\csname LT5\endcsname{\color{black}}%
      \expandafter\def\csname LT6\endcsname{\color{black}}%
      \expandafter\def\csname LT7\endcsname{\color{black}}%
      \expandafter\def\csname LT8\endcsname{\color{black}}%
    \fi
  \fi
    \setlength{\unitlength}{0.0500bp}%
    \ifx\gptboxheight\undefined%
      \newlength{\gptboxheight}%
      \newlength{\gptboxwidth}%
      \newsavebox{\gptboxtext}%
    \fi%
    \setlength{\fboxrule}{0.5pt}%
    \setlength{\fboxsep}{1pt}%
    \definecolor{tbcol}{rgb}{1,1,1}%
\begin{picture}(7200.00,5040.00)%
    \gplgaddtomacro\gplbacktext{%
      \csname LTb\endcsname%%
      \put(588,448){\makebox(0,0)[r]{\strut{}$-0.01$}}%
      \put(588,987){\makebox(0,0)[r]{\strut{}$-0.005$}}%
      \put(588,1526){\makebox(0,0)[r]{\strut{}$0$}}%
      \put(588,2065){\makebox(0,0)[r]{\strut{}$0.005$}}%
      \put(588,2604){\makebox(0,0)[r]{\strut{}$0.01$}}%
      \put(588,3142){\makebox(0,0)[r]{\strut{}$0.015$}}%
      \put(588,3681){\makebox(0,0)[r]{\strut{}$0.02$}}%
      \put(588,4220){\makebox(0,0)[r]{\strut{}$0.025$}}%
      \put(588,4759){\makebox(0,0)[r]{\strut{}$0.03$}}%
      \put(672,308){\makebox(0,0){\strut{}$0$}}%
      \put(1146,308){\makebox(0,0){\strut{}$0.5$}}%
      \put(1620,308){\makebox(0,0){\strut{}$1$}}%
      \put(2094,308){\makebox(0,0){\strut{}$1.5$}}%
      \put(2567,308){\makebox(0,0){\strut{}$2$}}%
      \put(3041,308){\makebox(0,0){\strut{}$2.5$}}%
      \put(3515,308){\makebox(0,0){\strut{}$3$}}%
    }%
    \gplgaddtomacro\gplfronttext{%
      \csname LTb\endcsname%%
      \put(-91,2603){\rotatebox{-270}{\makebox(0,0){\strut{}$J_1$ [N$\cdot$m$\cdot$s]}}}%
      \put(2093,98){\makebox(0,0){\strut{}$T$ [s]}}%
      \csname LTb\endcsname%%
      \put(2093,-211){\makebox(0,0){\large \hspace*{-5mm} (a) $J_1$ vs $T$ where $\dth_{1}^{\ast} = 1.0$ [rad/s]}}%
    }%
    \gplgaddtomacro\gplbacktext{%
      \csname LTb\endcsname%%
      \put(4188,448){\makebox(0,0)[r]{\strut{}$0$}}%
      \put(4188,1167){\makebox(0,0)[r]{\strut{}$0.005$}}%
      \put(4188,1885){\makebox(0,0)[r]{\strut{}$0.01$}}%
      \put(4188,2604){\makebox(0,0)[r]{\strut{}$0.015$}}%
      \put(4188,3322){\makebox(0,0)[r]{\strut{}$0.02$}}%
      \put(4188,4041){\makebox(0,0)[r]{\strut{}$0.025$}}%
      \put(4188,4759){\makebox(0,0)[r]{\strut{}$0.03$}}%
      \put(4272,308){\makebox(0,0){\strut{}$0$}}%
      \put(4746,308){\makebox(0,0){\strut{}$0.5$}}%
      \put(5220,308){\makebox(0,0){\strut{}$1$}}%
      \put(5694,308){\makebox(0,0){\strut{}$1.5$}}%
      \put(6167,308){\makebox(0,0){\strut{}$2$}}%
      \put(6641,308){\makebox(0,0){\strut{}$2.5$}}%
      \put(7115,308){\makebox(0,0){\strut{}$3$}}%
    }%
    \gplgaddtomacro\gplfronttext{%
      \csname LTb\endcsname%%
      \put(5693,98){\makebox(0,0){\strut{}$\dth_{1}^{\ast}$ [rad/s]}}%
      \csname LTb\endcsname%%
      \put(5693,-211){\makebox(0,0){\large \hspace*{-5mm} (b) $J_1$ vs $\dth_{1}^{\ast}$ where $T = 0.7$ [s]}}%
    }%
    \gplbacktext
    \put(0,0){\includegraphics[width={360.00bp},height={252.00bp}]{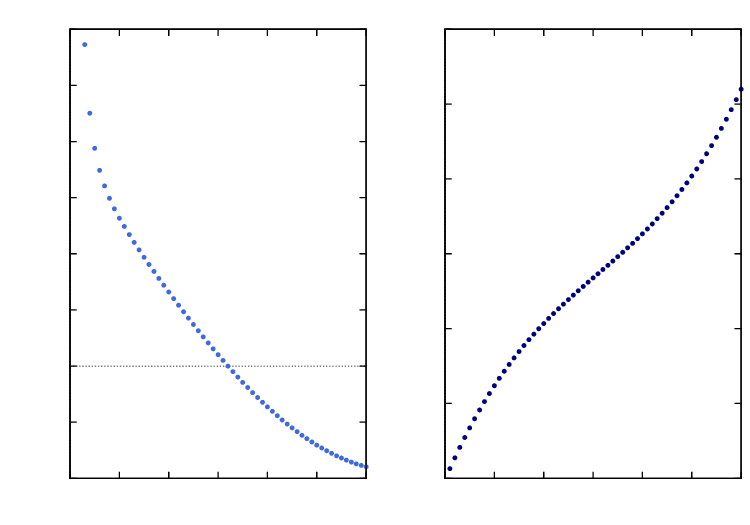}}%
    \gplfronttext
  \end{picture}%
\endgroup

%% file: fig43a.tex
% GNUPLOT: LaTeX picture with Postscript
\begingroup
  \makeatletter
  \providecommand\color[2][]{%
    \GenericError{(gnuplot) \space\space\space\@spaces}{%
      Package color not loaded in conjunction with
      terminal option `colourtext'%
    }{See the gnuplot documentation for explanation.%
    }{Either use 'blacktext' in gnuplot or load the package
      color.sty in LaTeX.}%
    \renewcommand\color[2][]{}%
  }%
  \providecommand\includegraphics[2][]{%
    \GenericError{(gnuplot) \space\space\space\@spaces}{%
      Package graphicx or graphics not loaded%
    }{See the gnuplot documentation for explanation.%
    }{The gnuplot epslatex terminal needs graphicx.sty or graphics.sty.}%
    \renewcommand\includegraphics[2][]{}%
  }%
  \providecommand\rotatebox[2]{#2}%
  \@ifundefined{ifGPcolor}{%
    \newif\ifGPcolor
    \GPcolortrue
  }{}%
  \@ifundefined{ifGPblacktext}{%
    \newif\ifGPblacktext
    \GPblacktexttrue
  }{}%
  % define a \g@addto@macro without @ in the name:
  \let\gplgaddtomacro\g@addto@macro
  % define empty templates for all commands taking text:
  \gdef\gplbacktext{}%
  \gdef\gplfronttext{}%
  \makeatother
  \ifGPblacktext
    % no textcolor at all
    \def\colorrgb#1{}%
    \def\colorgray#1{}%
  \else
    % gray or color?
    \ifGPcolor
      \def\colorrgb#1{\color[rgb]{#1}}%
      \def\colorgray#1{\color[gray]{#1}}%
      \expandafter\def\csname LTw\endcsname{\color{white}}%
      \expandafter\def\csname LTb\endcsname{\color{black}}%
      \expandafter\def\csname LTa\endcsname{\color{black}}%
      \expandafter\def\csname LT0\endcsname{\color[rgb]{1,0,0}}%
      \expandafter\def\csname LT1\endcsname{\color[rgb]{0,1,0}}%
      \expandafter\def\csname LT2\endcsname{\color[rgb]{0,0,1}}%
      \expandafter\def\csname LT3\endcsname{\color[rgb]{1,0,1}}%
      \expandafter\def\csname LT4\endcsname{\color[rgb]{0,1,1}}%
      \expandafter\def\csname LT5\endcsname{\color[rgb]{1,1,0}}%
      \expandafter\def\csname LT6\endcsname{\color[rgb]{0,0,0}}%
      \expandafter\def\csname LT7\endcsname{\color[rgb]{1,0.3,0}}%
      \expandafter\def\csname LT8\endcsname{\color[rgb]{0.5,0.5,0.5}}%
    \else
      % gray
      \def\colorrgb#1{\color{black}}%
      \def\colorgray#1{\color[gray]{#1}}%
      \expandafter\def\csname LTw\endcsname{\color{white}}%
      \expandafter\def\csname LTb\endcsname{\color{black}}%
      \expandafter\def\csname LTa\endcsname{\color{black}}%
      \expandafter\def\csname LT0\endcsname{\color{black}}%
      \expandafter\def\csname LT1\endcsname{\color{black}}%
      \expandafter\def\csname LT2\endcsname{\color{black}}%
      \expandafter\def\csname LT3\endcsname{\color{black}}%
      \expandafter\def\csname LT4\endcsname{\color{black}}%
      \expandafter\def\csname LT5\endcsname{\color{black}}%
      \expandafter\def\csname LT6\endcsname{\color{black}}%
      \expandafter\def\csname LT7\endcsname{\color{black}}%
      \expandafter\def\csname LT8\endcsname{\color{black}}%
    \fi
  \fi
    \setlength{\unitlength}{0.0500bp}%
    \ifx\gptboxheight\undefined%
      \newlength{\gptboxheight}%
      \newlength{\gptboxwidth}%
      \newsavebox{\gptboxtext}%
    \fi%
    \setlength{\fboxrule}{0.5pt}%
    \setlength{\fboxsep}{1pt}%
    \definecolor{tbcol}{rgb}{1,1,1}%
\begin{picture}(7200.00,2520.00)%
    \gplgaddtomacro\gplbacktext{%
      \csname LTb\endcsname%%
      \put(504,448){\makebox(0,0)[r]{\strut{}$-2$}}%
      \put(504,770){\makebox(0,0)[r]{\strut{}$-1$}}%
      \put(504,1092){\makebox(0,0)[r]{\strut{}$0$}}%
      \put(504,1414){\makebox(0,0)[r]{\strut{}$1$}}%
      \put(504,1736){\makebox(0,0)[r]{\strut{}$2$}}%
      \put(504,2058){\makebox(0,0)[r]{\strut{}$3$}}%
      \put(504,2380){\makebox(0,0)[r]{\strut{}$4$}}%
      \put(588,308){\makebox(0,0){\strut{}$0$}}%
      \put(1877,308){\makebox(0,0){\strut{}$1$}}%
      \put(3165,308){\makebox(0,0){\strut{}$2$}}%
      \put(4454,308){\makebox(0,0){\strut{}$3$}}%
      \put(5742,308){\makebox(0,0){\strut{}$4$}}%
      \put(7031,308){\makebox(0,0){\strut{}$5$}}%
    }%
    \gplgaddtomacro\gplfronttext{%
      \csname LTb\endcsname%%
      \put(119,1414){\rotatebox{-270}{\makebox(0,0){\strut{}Angular position [rad]}}}%
      \put(3809,98){\makebox(0,0){\strut{}Time [s]}}%
      \csname LTb\endcsname%%
      \put(5645,2212){\makebox(0,0)[l]{\strut{}$\theta_1$}}%
      \csname LTb\endcsname%%
      \put(6212,2212){\makebox(0,0)[l]{\strut{}$\theta_2$}}%
      \csname LTb\endcsname%%
      \put(6779,2212){\makebox(0,0)[l]{\strut{}$\theta_3$}}%
    }%
    \gplbacktext
    \put(0,0){\includegraphics[width={360.00bp},height={126.00bp}]{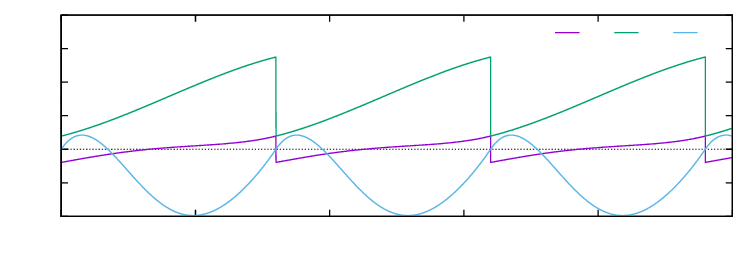}}%
    \gplfronttext
  \end{picture}%
\endgroup

%% file: fig43b.tex
% GNUPLOT: LaTeX picture with Postscript
\begingroup
  \makeatletter
  \providecommand\color[2][]{%
    \GenericError{(gnuplot) \space\space\space\@spaces}{%
      Package color not loaded in conjunction with
      terminal option `colourtext'%
    }{See the gnuplot documentation for explanation.%
    }{Either use 'blacktext' in gnuplot or load the package
      color.sty in LaTeX.}%
    \renewcommand\color[2][]{}%
  }%
  \providecommand\includegraphics[2][]{%
    \GenericError{(gnuplot) \space\space\space\@spaces}{%
      Package graphicx or graphics not loaded%
    }{See the gnuplot documentation for explanation.%
    }{The gnuplot epslatex terminal needs graphicx.sty or graphics.sty.}%
    \renewcommand\includegraphics[2][]{}%
  }%
  \providecommand\rotatebox[2]{#2}%
  \@ifundefined{ifGPcolor}{%
    \newif\ifGPcolor
    \GPcolortrue
  }{}%
  \@ifundefined{ifGPblacktext}{%
    \newif\ifGPblacktext
    \GPblacktexttrue
  }{}%
  % define a \g@addto@macro without @ in the name:
  \let\gplgaddtomacro\g@addto@macro
  % define empty templates for all commands taking text:
  \gdef\gplbacktext{}%
  \gdef\gplfronttext{}%
  \makeatother
  \ifGPblacktext
    % no textcolor at all
    \def\colorrgb#1{}%
    \def\colorgray#1{}%
  \else
    % gray or color?
    \ifGPcolor
      \def\colorrgb#1{\color[rgb]{#1}}%
      \def\colorgray#1{\color[gray]{#1}}%
      \expandafter\def\csname LTw\endcsname{\color{white}}%
      \expandafter\def\csname LTb\endcsname{\color{black}}%
      \expandafter\def\csname LTa\endcsname{\color{black}}%
      \expandafter\def\csname LT0\endcsname{\color[rgb]{1,0,0}}%
      \expandafter\def\csname LT1\endcsname{\color[rgb]{0,1,0}}%
      \expandafter\def\csname LT2\endcsname{\color[rgb]{0,0,1}}%
      \expandafter\def\csname LT3\endcsname{\color[rgb]{1,0,1}}%
      \expandafter\def\csname LT4\endcsname{\color[rgb]{0,1,1}}%
      \expandafter\def\csname LT5\endcsname{\color[rgb]{1,1,0}}%
      \expandafter\def\csname LT6\endcsname{\color[rgb]{0,0,0}}%
      \expandafter\def\csname LT7\endcsname{\color[rgb]{1,0.3,0}}%
      \expandafter\def\csname LT8\endcsname{\color[rgb]{0.5,0.5,0.5}}%
    \else
      % gray
      \def\colorrgb#1{\color{black}}%
      \def\colorgray#1{\color[gray]{#1}}%
      \expandafter\def\csname LTw\endcsname{\color{white}}%
      \expandafter\def\csname LTb\endcsname{\color{black}}%
      \expandafter\def\csname LTa\endcsname{\color{black}}%
      \expandafter\def\csname LT0\endcsname{\color{black}}%
      \expandafter\def\csname LT1\endcsname{\color{black}}%
      \expandafter\def\csname LT2\endcsname{\color{black}}%
      \expandafter\def\csname LT3\endcsname{\color{black}}%
      \expandafter\def\csname LT4\endcsname{\color{black}}%
      \expandafter\def\csname LT5\endcsname{\color{black}}%
      \expandafter\def\csname LT6\endcsname{\color{black}}%
      \expandafter\def\csname LT7\endcsname{\color{black}}%
      \expandafter\def\csname LT8\endcsname{\color{black}}%
    \fi
  \fi
    \setlength{\unitlength}{0.0500bp}%
    \ifx\gptboxheight\undefined%
      \newlength{\gptboxheight}%
      \newlength{\gptboxwidth}%
      \newsavebox{\gptboxtext}%
    \fi%
    \setlength{\fboxrule}{0.5pt}%
    \setlength{\fboxsep}{1pt}%
    \definecolor{tbcol}{rgb}{1,1,1}%
\begin{picture}(7200.00,2520.00)%
    \gplgaddtomacro\gplbacktext{%
      \csname LTb\endcsname%%
      \put(504,448){\makebox(0,0)[r]{\strut{}$-6$}}%
      \put(504,724){\makebox(0,0)[r]{\strut{}$-4$}}%
      \put(504,1000){\makebox(0,0)[r]{\strut{}$-2$}}%
      \put(504,1276){\makebox(0,0)[r]{\strut{}$0$}}%
      \put(504,1552){\makebox(0,0)[r]{\strut{}$2$}}%
      \put(504,1828){\makebox(0,0)[r]{\strut{}$4$}}%
      \put(504,2104){\makebox(0,0)[r]{\strut{}$6$}}%
      \put(504,2380){\makebox(0,0)[r]{\strut{}$8$}}%
      \put(588,308){\makebox(0,0){\strut{}$0$}}%
      \put(1877,308){\makebox(0,0){\strut{}$1$}}%
      \put(3165,308){\makebox(0,0){\strut{}$2$}}%
      \put(4454,308){\makebox(0,0){\strut{}$3$}}%
      \put(5742,308){\makebox(0,0){\strut{}$4$}}%
      \put(7031,308){\makebox(0,0){\strut{}$5$}}%
    }%
    \gplgaddtomacro\gplfronttext{%
      \csname LTb\endcsname%%
      \put(119,1414){\rotatebox{-270}{\makebox(0,0){\strut{}Angular velocity [rad/s]}}}%
      \put(3809,98){\makebox(0,0){\strut{}Time [s]}}%
      \csname LTb\endcsname%%
      \put(5645,2247){\makebox(0,0)[l]{\strut{}$\dth_1$}}%
      \csname LTb\endcsname%%
      \put(6212,2247){\makebox(0,0)[l]{\strut{}$\dth_2$}}%
      \csname LTb\endcsname%%
      \put(6779,2247){\makebox(0,0)[l]{\strut{}$\dth_3$}}%
    }%
    \gplbacktext
    \put(0,0){\includegraphics[width={360.00bp},height={126.00bp}]{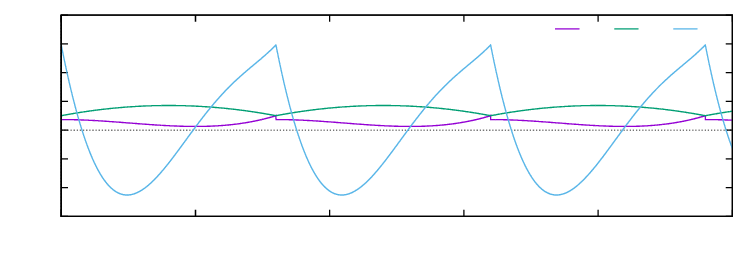}}%
    \gplfronttext
  \end{picture}%
\endgroup

%% file: fig43c.tex
% GNUPLOT: LaTeX picture with Postscript
\begingroup
  \makeatletter
  \providecommand\color[2][]{%
    \GenericError{(gnuplot) \space\space\space\@spaces}{%
      Package color not loaded in conjunction with
      terminal option `colourtext'%
    }{See the gnuplot documentation for explanation.%
    }{Either use 'blacktext' in gnuplot or load the package
      color.sty in LaTeX.}%
    \renewcommand\color[2][]{}%
  }%
  \providecommand\includegraphics[2][]{%
    \GenericError{(gnuplot) \space\space\space\@spaces}{%
      Package graphicx or graphics not loaded%
    }{See the gnuplot documentation for explanation.%
    }{The gnuplot epslatex terminal needs graphicx.sty or graphics.sty.}%
    \renewcommand\includegraphics[2][]{}%
  }%
  \providecommand\rotatebox[2]{#2}%
  \@ifundefined{ifGPcolor}{%
    \newif\ifGPcolor
    \GPcolortrue
  }{}%
  \@ifundefined{ifGPblacktext}{%
    \newif\ifGPblacktext
    \GPblacktexttrue
  }{}%
  % define a \g@addto@macro without @ in the name:
  \let\gplgaddtomacro\g@addto@macro
  % define empty templates for all commands taking text:
  \gdef\gplbacktext{}%
  \gdef\gplfronttext{}%
  \makeatother
  \ifGPblacktext
    % no textcolor at all
    \def\colorrgb#1{}%
    \def\colorgray#1{}%
  \else
    % gray or color?
    \ifGPcolor
      \def\colorrgb#1{\color[rgb]{#1}}%
      \def\colorgray#1{\color[gray]{#1}}%
      \expandafter\def\csname LTw\endcsname{\color{white}}%
      \expandafter\def\csname LTb\endcsname{\color{black}}%
      \expandafter\def\csname LTa\endcsname{\color{black}}%
      \expandafter\def\csname LT0\endcsname{\color[rgb]{1,0,0}}%
      \expandafter\def\csname LT1\endcsname{\color[rgb]{0,1,0}}%
      \expandafter\def\csname LT2\endcsname{\color[rgb]{0,0,1}}%
      \expandafter\def\csname LT3\endcsname{\color[rgb]{1,0,1}}%
      \expandafter\def\csname LT4\endcsname{\color[rgb]{0,1,1}}%
      \expandafter\def\csname LT5\endcsname{\color[rgb]{1,1,0}}%
      \expandafter\def\csname LT6\endcsname{\color[rgb]{0,0,0}}%
      \expandafter\def\csname LT7\endcsname{\color[rgb]{1,0.3,0}}%
      \expandafter\def\csname LT8\endcsname{\color[rgb]{0.5,0.5,0.5}}%
    \else
      % gray
      \def\colorrgb#1{\color{black}}%
      \def\colorgray#1{\color[gray]{#1}}%
      \expandafter\def\csname LTw\endcsname{\color{white}}%
      \expandafter\def\csname LTb\endcsname{\color{black}}%
      \expandafter\def\csname LTa\endcsname{\color{black}}%
      \expandafter\def\csname LT0\endcsname{\color{black}}%
      \expandafter\def\csname LT1\endcsname{\color{black}}%
      \expandafter\def\csname LT2\endcsname{\color{black}}%
      \expandafter\def\csname LT3\endcsname{\color{black}}%
      \expandafter\def\csname LT4\endcsname{\color{black}}%
      \expandafter\def\csname LT5\endcsname{\color{black}}%
      \expandafter\def\csname LT6\endcsname{\color{black}}%
      \expandafter\def\csname LT7\endcsname{\color{black}}%
      \expandafter\def\csname LT8\endcsname{\color{black}}%
    \fi
  \fi
    \setlength{\unitlength}{0.0500bp}%
    \ifx\gptboxheight\undefined%
      \newlength{\gptboxheight}%
      \newlength{\gptboxwidth}%
      \newsavebox{\gptboxtext}%
    \fi%
    \setlength{\fboxrule}{0.5pt}%
    \setlength{\fboxsep}{1pt}%
    \definecolor{tbcol}{rgb}{1,1,1}%
\begin{picture}(7200.00,2520.00)%
    \gplgaddtomacro\gplbacktext{%
      \csname LTb\endcsname%%
      \put(504,448){\makebox(0,0)[r]{\strut{}$-4$}}%
      \put(504,690){\makebox(0,0)[r]{\strut{}$-2$}}%
      \put(504,931){\makebox(0,0)[r]{\strut{}$0$}}%
      \put(504,1173){\makebox(0,0)[r]{\strut{}$2$}}%
      \put(504,1414){\makebox(0,0)[r]{\strut{}$4$}}%
      \put(504,1656){\makebox(0,0)[r]{\strut{}$6$}}%
      \put(504,1897){\makebox(0,0)[r]{\strut{}$8$}}%
      \put(504,2139){\makebox(0,0)[r]{\strut{}$10$}}%
      \put(504,2380){\makebox(0,0)[r]{\strut{}$12$}}%
      \put(588,308){\makebox(0,0){\strut{}$0$}}%
      \put(1877,308){\makebox(0,0){\strut{}$1$}}%
      \put(3165,308){\makebox(0,0){\strut{}$2$}}%
      \put(4454,308){\makebox(0,0){\strut{}$3$}}%
      \put(5742,308){\makebox(0,0){\strut{}$4$}}%
      \put(7031,308){\makebox(0,0){\strut{}$5$}}%
    }%
    \gplgaddtomacro\gplfronttext{%
      \csname LTb\endcsname%%
      \put(119,1414){\rotatebox{-270}{\makebox(0,0){\strut{}Control input [N$\cdot$m]}}}%
      \put(3809,98){\makebox(0,0){\strut{}Time [s]}}%
      \csname LTb\endcsname%%
      \put(1071,2247){\makebox(0,0)[l]{\strut{}$u_1$}}%
      \csname LTb\endcsname%%
      \put(1638,2247){\makebox(0,0)[l]{\strut{}$u_2$}}%
    }%
    \gplbacktext
    \put(0,0){\includegraphics[width={360.00bp},height={126.00bp}]{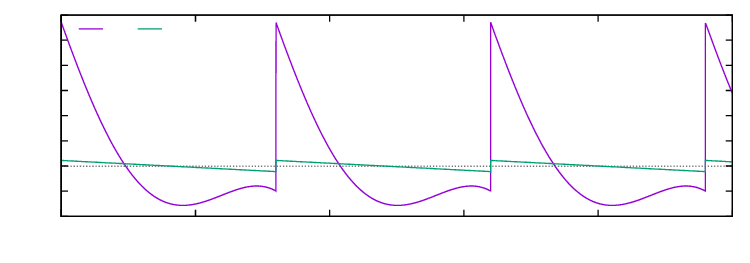}}%
    \gplfronttext
  \end{picture}%
\endgroup

%% file: fig45.tex
% GNUPLOT: LaTeX picture with Postscript
\begingroup
  \makeatletter
  \providecommand\color[2][]{%
    \GenericError{(gnuplot) \space\space\space\@spaces}{%
      Package color not loaded in conjunction with
      terminal option `colourtext'%
    }{See the gnuplot documentation for explanation.%
    }{Either use 'blacktext' in gnuplot or load the package
      color.sty in LaTeX.}%
    \renewcommand\color[2][]{}%
  }%
  \providecommand\includegraphics[2][]{%
    \GenericError{(gnuplot) \space\space\space\@spaces}{%
      Package graphicx or graphics not loaded%
    }{See the gnuplot documentation for explanation.%
    }{The gnuplot epslatex terminal needs graphicx.sty or graphics.sty.}%
    \renewcommand\includegraphics[2][]{}%
  }%
  \providecommand\rotatebox[2]{#2}%
  \@ifundefined{ifGPcolor}{%
    \newif\ifGPcolor
    \GPcolortrue
  }{}%
  \@ifundefined{ifGPblacktext}{%
    \newif\ifGPblacktext
    \GPblacktexttrue
  }{}%
  % define a \g@addto@macro without @ in the name:
  \let\gplgaddtomacro\g@addto@macro
  % define empty templates for all commands taking text:
  \gdef\gplbacktext{}%
  \gdef\gplfronttext{}%
  \makeatother
  \ifGPblacktext
    % no textcolor at all
    \def\colorrgb#1{}%
    \def\colorgray#1{}%
  \else
    % gray or color?
    \ifGPcolor
      \def\colorrgb#1{\color[rgb]{#1}}%
      \def\colorgray#1{\color[gray]{#1}}%
      \expandafter\def\csname LTw\endcsname{\color{white}}%
      \expandafter\def\csname LTb\endcsname{\color{black}}%
      \expandafter\def\csname LTa\endcsname{\color{black}}%
      \expandafter\def\csname LT0\endcsname{\color[rgb]{1,0,0}}%
      \expandafter\def\csname LT1\endcsname{\color[rgb]{0,1,0}}%
      \expandafter\def\csname LT2\endcsname{\color[rgb]{0,0,1}}%
      \expandafter\def\csname LT3\endcsname{\color[rgb]{1,0,1}}%
      \expandafter\def\csname LT4\endcsname{\color[rgb]{0,1,1}}%
      \expandafter\def\csname LT5\endcsname{\color[rgb]{1,1,0}}%
      \expandafter\def\csname LT6\endcsname{\color[rgb]{0,0,0}}%
      \expandafter\def\csname LT7\endcsname{\color[rgb]{1,0.3,0}}%
      \expandafter\def\csname LT8\endcsname{\color[rgb]{0.5,0.5,0.5}}%
    \else
      % gray
      \def\colorrgb#1{\color{black}}%
      \def\colorgray#1{\color[gray]{#1}}%
      \expandafter\def\csname LTw\endcsname{\color{white}}%
      \expandafter\def\csname LTb\endcsname{\color{black}}%
      \expandafter\def\csname LTa\endcsname{\color{black}}%
      \expandafter\def\csname LT0\endcsname{\color{black}}%
      \expandafter\def\csname LT1\endcsname{\color{black}}%
      \expandafter\def\csname LT2\endcsname{\color{black}}%
      \expandafter\def\csname LT3\endcsname{\color{black}}%
      \expandafter\def\csname LT4\endcsname{\color{black}}%
      \expandafter\def\csname LT5\endcsname{\color{black}}%
      \expandafter\def\csname LT6\endcsname{\color{black}}%
      \expandafter\def\csname LT7\endcsname{\color{black}}%
      \expandafter\def\csname LT8\endcsname{\color{black}}%
    \fi
  \fi
    \setlength{\unitlength}{0.0500bp}%
    \ifx\gptboxheight\undefined%
      \newlength{\gptboxheight}%
      \newlength{\gptboxwidth}%
      \newsavebox{\gptboxtext}%
    \fi%
    \setlength{\fboxrule}{0.5pt}%
    \setlength{\fboxsep}{1pt}%
    \definecolor{tbcol}{rgb}{1,1,1}%
\begin{picture}(7200.00,5040.00)%
    \gplgaddtomacro\gplbacktext{%
      \csname LTb\endcsname%%
      \put(504,448){\makebox(0,0)[r]{\strut{}$-0.01$}}%
      \put(504,1190){\makebox(0,0)[r]{\strut{}$0$}}%
      \put(504,1932){\makebox(0,0)[r]{\strut{}$0.01$}}%
      \put(504,2673){\makebox(0,0)[r]{\strut{}$0.02$}}%
      \put(504,3415){\makebox(0,0)[r]{\strut{}$0.03$}}%
      \put(504,4157){\makebox(0,0)[r]{\strut{}$0.04$}}%
      \put(504,4899){\makebox(0,0)[r]{\strut{}$0.05$}}%
      \put(588,308){\makebox(0,0){\strut{}$0$}}%
      \put(1662,308){\makebox(0,0){\strut{}$0.5$}}%
      \put(2736,308){\makebox(0,0){\strut{}$1$}}%
      \put(3810,308){\makebox(0,0){\strut{}$1.5$}}%
      \put(4883,308){\makebox(0,0){\strut{}$2$}}%
      \put(5957,308){\makebox(0,0){\strut{}$2.5$}}%
      \put(7031,308){\makebox(0,0){\strut{}$3$}}%
    }%
    \gplgaddtomacro\gplfronttext{%
      \csname LTb\endcsname%%
      \put(-7,2673){\rotatebox{-270}{\makebox(0,0){\strut{}$J_1$ [N$\cdot$m$\cdot$s]}}}%
      \put(3809,98){\makebox(0,0){\strut{}$T$ [s]}}%
      \csname LTb\endcsname%%
      \put(2650,4576){\makebox(0,0)[l]{\strut{}$\dth_1^{\ast} = 0.5$}}%
      \csname LTb\endcsname%%
      \put(2650,4226){\makebox(0,0)[l]{\strut{}$\dth_1^{\ast} = 1.0$}}%
      \csname LTb\endcsname%%
      \put(2650,3876){\makebox(0,0)[l]{\strut{}$\dth_1^{\ast} = 1.5$}}%
      \csname LTb\endcsname%%
      \put(3805,4576){\makebox(0,0)[l]{\strut{}$\dth_1^{\ast} = 2.0$}}%
      \csname LTb\endcsname%%
      \put(3805,4226){\makebox(0,0)[l]{\strut{}$\dth_1^{\ast} = 2.5$}}%
      \csname LTb\endcsname%%
      \put(3805,3876){\makebox(0,0)[l]{\strut{}$\dth_1^{\ast} = 3.0$}}%
    }%
    \gplbacktext
    \put(0,0){\includegraphics[width={360.00bp},height={252.00bp}]{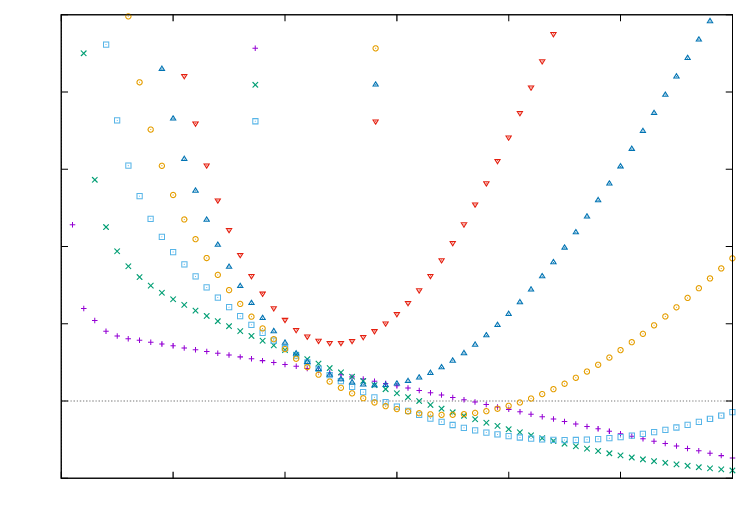}}%
    \gplfronttext
  \end{picture}%
\endgroup

%% file: fig46.tex
% GNUPLOT: LaTeX picture with Postscript
\begingroup
  \makeatletter
  \providecommand\color[2][]{%
    \GenericError{(gnuplot) \space\space\space\@spaces}{%
      Package color not loaded in conjunction with
      terminal option `colourtext'%
    }{See the gnuplot documentation for explanation.%
    }{Either use 'blacktext' in gnuplot or load the package
      color.sty in LaTeX.}%
    \renewcommand\color[2][]{}%
  }%
  \providecommand\includegraphics[2][]{%
    \GenericError{(gnuplot) \space\space\space\@spaces}{%
      Package graphicx or graphics not loaded%
    }{See the gnuplot documentation for explanation.%
    }{The gnuplot epslatex terminal needs graphicx.sty or graphics.sty.}%
    \renewcommand\includegraphics[2][]{}%
  }%
  \providecommand\rotatebox[2]{#2}%
  \@ifundefined{ifGPcolor}{%
    \newif\ifGPcolor
    \GPcolortrue
  }{}%
  \@ifundefined{ifGPblacktext}{%
    \newif\ifGPblacktext
    \GPblacktexttrue
  }{}%
  % define a \g@addto@macro without @ in the name:
  \let\gplgaddtomacro\g@addto@macro
  % define empty templates for all commands taking text:
  \gdef\gplbacktext{}%
  \gdef\gplfronttext{}%
  \makeatother
  \ifGPblacktext
    % no textcolor at all
    \def\colorrgb#1{}%
    \def\colorgray#1{}%
  \else
    % gray or color?
    \ifGPcolor
      \def\colorrgb#1{\color[rgb]{#1}}%
      \def\colorgray#1{\color[gray]{#1}}%
      \expandafter\def\csname LTw\endcsname{\color{white}}%
      \expandafter\def\csname LTb\endcsname{\color{black}}%
      \expandafter\def\csname LTa\endcsname{\color{black}}%
      \expandafter\def\csname LT0\endcsname{\color[rgb]{1,0,0}}%
      \expandafter\def\csname LT1\endcsname{\color[rgb]{0,1,0}}%
      \expandafter\def\csname LT2\endcsname{\color[rgb]{0,0,1}}%
      \expandafter\def\csname LT3\endcsname{\color[rgb]{1,0,1}}%
      \expandafter\def\csname LT4\endcsname{\color[rgb]{0,1,1}}%
      \expandafter\def\csname LT5\endcsname{\color[rgb]{1,1,0}}%
      \expandafter\def\csname LT6\endcsname{\color[rgb]{0,0,0}}%
      \expandafter\def\csname LT7\endcsname{\color[rgb]{1,0.3,0}}%
      \expandafter\def\csname LT8\endcsname{\color[rgb]{0.5,0.5,0.5}}%
    \else
      % gray
      \def\colorrgb#1{\color{black}}%
      \def\colorgray#1{\color[gray]{#1}}%
      \expandafter\def\csname LTw\endcsname{\color{white}}%
      \expandafter\def\csname LTb\endcsname{\color{black}}%
      \expandafter\def\csname LTa\endcsname{\color{black}}%
      \expandafter\def\csname LT0\endcsname{\color{black}}%
      \expandafter\def\csname LT1\endcsname{\color{black}}%
      \expandafter\def\csname LT2\endcsname{\color{black}}%
      \expandafter\def\csname LT3\endcsname{\color{black}}%
      \expandafter\def\csname LT4\endcsname{\color{black}}%
      \expandafter\def\csname LT5\endcsname{\color{black}}%
      \expandafter\def\csname LT6\endcsname{\color{black}}%
      \expandafter\def\csname LT7\endcsname{\color{black}}%
      \expandafter\def\csname LT8\endcsname{\color{black}}%
    \fi
  \fi
    \setlength{\unitlength}{0.0500bp}%
    \ifx\gptboxheight\undefined%
      \newlength{\gptboxheight}%
      \newlength{\gptboxwidth}%
      \newsavebox{\gptboxtext}%
    \fi%
    \setlength{\fboxrule}{0.5pt}%
    \setlength{\fboxsep}{1pt}%
    \definecolor{tbcol}{rgb}{1,1,1}%
\begin{picture}(7200.00,5040.00)%
    \gplgaddtomacro\gplbacktext{%
      \csname LTb\endcsname%%
      \put(504,448){\makebox(0,0)[r]{\strut{}$-0.5$}}%
      \put(504,1338){\makebox(0,0)[r]{\strut{}$0$}}%
      \put(504,2228){\makebox(0,0)[r]{\strut{}$0.5$}}%
      \put(504,3119){\makebox(0,0)[r]{\strut{}$1$}}%
      \put(504,4009){\makebox(0,0)[r]{\strut{}$1.5$}}%
      \put(504,4899){\makebox(0,0)[r]{\strut{}$2$}}%
      \put(588,308){\makebox(0,0){\strut{}$-0.4$}}%
      \put(1393,308){\makebox(0,0){\strut{}$-0.3$}}%
      \put(2199,308){\makebox(0,0){\strut{}$-0.2$}}%
      \put(3004,308){\makebox(0,0){\strut{}$-0.1$}}%
      \put(3810,308){\makebox(0,0){\strut{}$0$}}%
      \put(4615,308){\makebox(0,0){\strut{}$0.1$}}%
      \put(5420,308){\makebox(0,0){\strut{}$0.2$}}%
      \put(6226,308){\makebox(0,0){\strut{}$0.3$}}%
      \put(7031,308){\makebox(0,0){\strut{}$0.4$}}%
    }%
    \gplgaddtomacro\gplfronttext{%
      \csname LTb\endcsname%%
      \put(-7,2673){\rotatebox{-270}{\makebox(0,0){\strut{}Angular velocity [rad/s]}}}%
      \put(3809,98){\makebox(0,0){\strut{}Angular position [rad]}}%
      \csname LTb\endcsname%%
      \put(1071,931){\makebox(0,0)[l]{\strut{}Short-period gait}}%
      \csname LTb\endcsname%%
      \put(1071,651){\makebox(0,0)[l]{\strut{}Long-period gait}}%
    }%
    \gplbacktext
    \put(0,0){\includegraphics[width={360.00bp},height={252.00bp}]{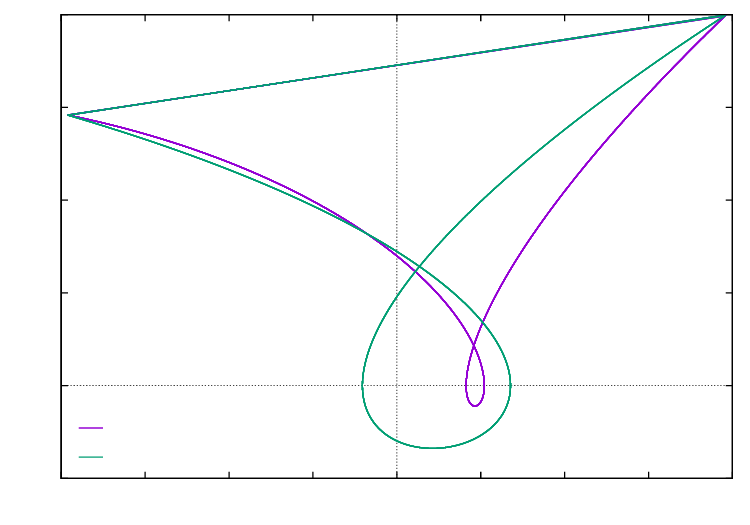}}%
    \gplfronttext
  \end{picture}%
\endgroup